\documentclass[
  theme=zenith,
  logo=header,
  paper=letterpaper,
  citestyle=authoryear
]{grounding}

\usepackage{bm}
\usepackage{longtable}
\usepackage{needspace}

\newcommand{\method}{\textup{\textsc{WA}\textit{R}\textsc{M}}}
\newcommand{\libscore}{99.3}
\newcommand{\rmscore}{86.6}

\title{Learning Which Experiences to Reuse\\in World Action Models}
\shorttitle{Learning Which Experiences to Reuse in World Action Models}
\pubdate{December 2026}

\author{%
  \authoremail{Wenzhan Li}{liwenzhan00@gmail.com}\aff{1,2}\eqcontrib\projlead,\quad
  Haomin Zuo\aff{1}\eqcontrib,\quad
  Zijie Zheng\aff{3},\quad
  Zijian Liang\aff{3,4},\\[2pt]
  Zhanhong Tan\aff{4},\quad
  Yujie Chen\aff{5},\quad
  Ruimao Zhang\aff{1},\quad
  \authoremail{Yulan Guo}{guoyulan@sysu.edu.cn}\aff{1}\href{mailto:guoyulan@sysu.edu.cn}{\corrauth}%
}

\affiliations{%
  \aff{1}Sun Yat-sen University\qquad
  \aff{2}Shenzhen Loop Area Institute\qquad
  \aff{3}Yuling Technology\\[1.5pt]
  \aff{4}Tsinghua University\qquad
  \aff{5}ETH Zurich%
}

\authornotes{\textsuperscript{*}Equal contribution.\quad \textsuperscript{\textdagger}Project leader.\quad {\fontsize{7.6}{8.5}\selectfont\faEnvelope[regular]}\,Corresponding author.}
\correspondence{}

\projectpage{https://grounding-labs.github.io/warm-project/}
\codeurl{}
\modelurl{}
\dataurl{}

\abstract{%
A robot can face the same scene at different stages of a task, even when each stage calls for a different action.
Retrieving demonstrations by visual similarity alone gives the robot the same choices in both cases and can exclude the motion it needs.
We introduce \method{}, a world--action model that predicts what should change next from the history of the current episode.
The model uses this forecast to search a shared demonstration bank for actions whose recorded effects match the required change. It then adapts the shortlisted actions to the current scene and compares their predicted effects with the same requirement.
Because even the best candidate can be unsuitable, a shared gate controls how strongly it shapes the starting sample and subsequent refinement while preserving episode history.
Across 40 LIBERO tasks and nine RMBench tasks, \method{} achieves \libscore\% and \rmscore\% success, respectively. On RMBench tasks requiring multiple past observations, it outperforms MemoryWAM by 5.8 percentage points.%
}


\begin{document}

\maketitle

\section{Introduction}
\label{sec:intro}

\begin{figure}[!t]
  \centering
  \includegraphics[width=\linewidth]{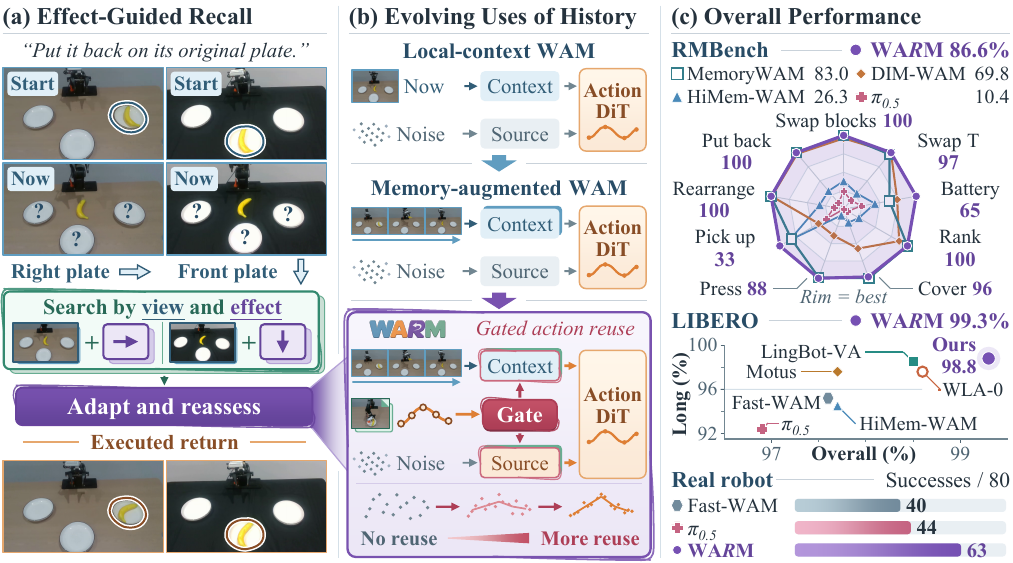}
  \caption{\textbf{History changes the shortlist.}
  (a) The pickup identifies the target plate. \method{} searches by current view (blue) and required effect (purple).
  (b) A shared gate controls how strongly the retrieved action guides generation.
  (c) RMBench axes run from zero to each task's best rate (Table~\ref{tab:rmbench}). Labels give raw percentages. LIBERO Overall includes Long. Robot trials use task-aware retrieval (20 per task).}
  \label{fig:leadin}
\end{figure}

A robot picks up an object, sets it down in a staging area, and must return it to its original plate (Figure~\ref{fig:leadin}a).
Once the plates are empty, the scene tells the robot where it \emph{can} place the object, while the earlier pickup tells it where it \emph{should}.
A robot counting button presses or deciding whether to retry an insertion faces a similar problem, since a familiar action can advance the task at one stage and undo progress at another.

World--action models (WAMs) couple visual prediction with action generation~\citep{bi2025motus,kim2026cosmospolicy,li2026lingbotva}.
Local-context WAMs act from the current view or a short history (Figure~\ref{fig:leadin}b), which may omit the interaction that determines the next action~\citep{kaelbling1998pomdp,dai2026robomme,lei2026robomemarena}.
Memory-augmented WAMs retain earlier observations or derive plans from them (Figure~\ref{fig:leadin}b)~\citep{yang2026memorywam,wang2026dimwam,zhao2026mapwam}.
Recent policies also combine visual history with experience prompts~\citep{zhou2026remembersmarter}, while trajectory retrieval and informed flow sources supply concrete examples of how to move~\citep{park2026recap,kang2026warmprior,jia2026a2a,machado2026lafm}.

When a policy retrieves actions from demonstrations, the point at which it uses its memory can determine which motions are available for reuse.
If two episodes reach the same staging view after pickups from different plates, visual search over a fixed bank gives both episodes the same shortlist.
If the shortlist omits every motion toward one of the plates, a ranker with perfect memory still has no such motion to select.
\emph{How can a world action model use history to decide which experiences to retrieve in the first place?}

Our approach uses the current episode to predict \emph{the change the task still requires} before consulting any demonstrations.
The pickup identifies the destination, so the policy can look for past motions that moved an object toward that plate.
Since a motion can still miss if the plate has shifted, we use the same requirement to compare the changes we expect the retrieved actions to produce here.

The \emph{World-Action-Retrospection Model} (\method{}, Figure~\ref{fig:leadin}b) implements this idea through \emph{effect-guided action recall}. It retains the closest visual neighbors and lets demonstrations from across tasks compete for the remaining places.
A past action can enter the shortlist even from a different starting view if its recorded effect matches the required change.
The policy adapts each shortlisted action to the current scene, then compares its predicted effect with that same requirement.

Even the top-ranked action can be a poor guide when every candidate misses the target. In \emph{gated action generation}, the policy learns how strongly the selected motion should shape the starting sample and the information used during refinement.
When the shared gate closes, the robot can still use its memory of the pickup to generate a fresh motion toward the original plate.

With one policy per control interface, \method{} achieves \libscore\% mean success across 40 LIBERO tasks and \rmscore\% across nine RMBench tasks~\citep{liu2023libero,chen2026rmbench}.
On the four RMBench tasks that require several past observations, it reaches 87.3\% compared with MemoryWAM's 81.5\%.
Our two contributions address different decisions in experience reuse.
\begin{itemize}
    \item A prediction made before retrieval determines which actions the model can consider. The model uses it to find past actions by recorded effect and reassess them after adaptation.
    \item We derive separate training signals for preference and reliance from the same demonstrations. This lets the policy rank actions within a set and withdraw even the best one from both decoder inputs when the whole set is unsuitable.
\end{itemize}

\section{Related Work}
\label{sec:related}

\paragraph{World--action modeling.}
Predictive policies derive actions from video plans~\citep{du2023unipi} or representations of future observations~\citep{tian2025seer,hu2025vpp}.
WAMs couple video and action generation~\citep{zhu2025uwm,bi2025motus,kim2026cosmospolicy,ye2026dreamzero}, including during pretraining~\citep{zhang2026lingbotva2}.
Fast-WAM uses video prediction only during training~\citep{yuan2026fastwam}.
Latent transitions can guide action decoding~\citep{ma2026pilot}, and $\Phi$-WAM gates the contribution of predicted future features~\citep{xie2026phiwam}.
WCD and WISE rank sampled action--future pairs before execution~\citep{zhang2026wcd,ahmed2026wise}.
\method{} searches demonstrations by observed effect and predicts how each shortlisted action would change the current scene after adaptation.

\paragraph{History and experience for long-horizon control.}
Policies track progress through recurrent state~\citep{guan2026dssp}, multiscale visual and semantic memory~\citep{shi2025memoryvla,torne2026mem}, or plans grounded in past events~\citep{sridhar2025memer,chen2026rmbench,zhao2026mapwam}.
MemoryWAM retains initial and recent frames alongside compact summaries of earlier observations~\citep{yang2026memorywam}.
Other WAMs select salient events~\citep{wang2026dimwam,sun2026himem} or store executed action prefixes alongside visual history~\citep{zhang2026m2wam}.
Action effects and prospective states link history to control~\citep{zhou2026actioneffect,guo2026chameleon}, while RM-WAM learns to gate historical features by varying the available history during training~\citep{miao2026rmwam}.
\method{} uses the current episode to infer what still needs to change.
This prediction guides the search across tasks and supplies a common reference for evaluating the retrieved actions.

\paragraph{Action generation and experience-informed priors.}
Policies predict action tokens~\citep{kim2025openvla}, decode action chunks from latent variables~\citep{zhao2023act}, or generate trajectories via diffusion or flow matching~\citep{chi2023diffusionpolicy,black2025pi0}.
Flow policies can start from recent actions, proprioceptive history, or learned priors~\citep{kang2026warmprior,jia2026a2a,machado2026lafm}.
For WAMs, $\Delta$-flow and $\sigma$-Shift construct priors from recent motion~\citep{zuo2026deltaflow,li2026sigmashift}.
ReCAP learns residual corrections to retrieved trajectories~\citep{park2026recap}.
F$^3$ learns from paired continuations when an operation record improves success and supplies selected records as a prefix and an action prior~\citep{huang2026f3}.
In \method{} (Figure~\ref{fig:architecture}), the match between predicted and required effects guides both action selection and the strength of reuse.
A shared gate controls how much the selected action shapes flow initialization and conditioning, so the policy can withdraw a proposal while retaining episode history.

\section{Selective Experience Reuse in \method{}}
\label{sec:method}

\begin{figure}[!t]
  \centering
  \includegraphics[width=\linewidth]{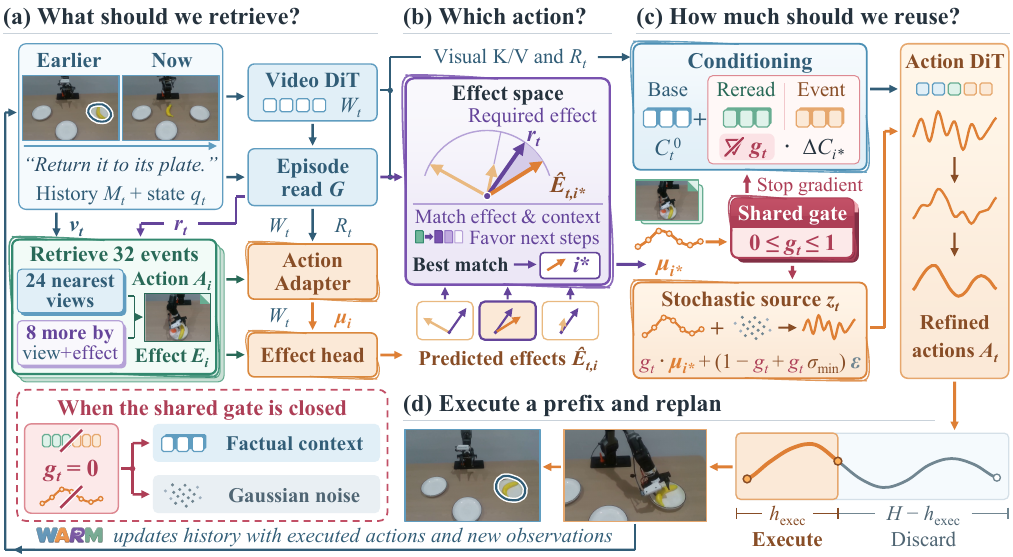}
  \caption{\textbf{One forecast guides search and selection.}
  (a) \method{} predicts the required effect $r_t$, keeps 24 visual matches and adds eight by $V_i+\beta\cos(r_t,E_i)$. Each event pairs an action $A_i$ with its recorded effect $E_i$.
  (b) \method{} selects $i^\star$ using context, event order and how well $\widehat E_{t,i}$ matches $r_t$ in direction and magnitude.
  (c) The shared gate (coral) scales the event's contribution to both conditioning and the initial sample. At $g_t=0$ (inset), only $C_t^0$ and noise remain.
  (d) \method{} executes a prefix and replans from the updated history.}
  \label{fig:architecture}
\end{figure}

At each replanning step $t$, \method{} predicts an action chunk $A_t=(a_t,\ldots,a_{t+H-1})$ of $H=32$ commands from the current observation, robot state, instruction, and episode history.
Figure~\ref{fig:architecture} illustrates two decisions that connect this history to action generation.
\emph{Which actions are worth considering?} A single forecast guides search by recorded effects and selection by predicted effects after adaptation.
\emph{How strongly should the selected action guide the robot?} A shared gate controls how much the proposal shapes the starting sample and each refinement step.

\subsection{Effect-Guided Action Recall}
\label{sec:compatibility}

\paragraph{Infer the required change before retrieval.}
One pass of the Fast-WAM video backbone~\citep{yuan2026fastwam} encodes the current observation $o_t$ into features $W_t$ and caches visual keys and values for action generation.
An attention module $G$ reads $W_t$, its spatial projection, the robot state $q_t$, the instruction $\ell$, and the episode history $\mathcal M_t$.
The history retains the initial view and records salient interactions, such as a gripper closing around an object, along with summaries of executed commands.
We mask the demonstration bank on this first read so that the robot determines what should change before seeing any proposed motion.
We retain the resulting tokens $R_t$ for action generation and project their mean to a vector $r_t$ that predicts the required change over the next $H$ commands.

\paragraph{Retrieve by recorded effect.}
Tasks with compatible controls share a policy and a fixed bank of training demonstrations.
Each event $i$ pairs an action chunk $A_i$ with a unit visual key $v_i$ for its starting view and an effect descriptor $E_i$.
To construct $E_i$, we compute the change in frozen DINOv2 features~\citep{oquab2024dinov2} between the start and end of the chunk on a $2\times2$ grid.
We give more weight to regions that changed most and retain a small contribution from their starting features (Appendix~\ref{app:effect_repr}).
Predicting $r_t$ in this same space lets the policy compare the change it seeks with changes observed across tasks.

The eligible bank $\mathcal B_t$ is independent of task IDs.
For the current visual key $v_t$, we compute visual similarity $V_i=v_t^\top v_i$ and effect similarity $D_i=\cos(r_t,E_i)$.
We keep the $p$ closest visual matches $P_t$ and fill the remaining slots in $\mathcal I_t$ by combining both scores,
\begin{equation}
\begin{aligned}
 P_t &= \operatorname{Top}_{p}(V),\\
 \mathcal I_t &= P_t \cup
 \underset{i\in\mathcal B_t\setminus P_t}{\operatorname{Top}_{K-p}}
 \bigl(V_i+\beta D_i\bigr).
\end{aligned}
\label{eq:retrieval}
\end{equation}
The weight $\beta$ controls how strongly recorded effects influence the search.
In the plate example, identical staging views give the same $V_i$ and hence the same $p=24$ protected neighbors.
The earlier pickup can shift $r_t$ toward a different destination, changing the scores $D_i$ for events competing for the remaining eight places.
A reach toward the right plate can therefore enter from outside the visual top $K=32$, even when most visual neighbors reach left.
We search the full bank using cached keys, discard the search scores, and evaluate adapted motions only for the shortlisted events.

\paragraph{Select by predicted effect.}
A reach that succeeded in the demonstration can still miss if the plate has moved.
For compatible absolute joint commands, we shift the arm targets by the difference between the current and recorded starting joint states.
This preserves the demonstrated joint displacements and leaves the gripper commands intact.
We then use the current features $W_t$, episode tokens $R_t$, state $q_t$, and instruction $\ell$ together with the timing of the demonstrated motion to predict a correction.
Bounding this correction in normalized action space keeps the proposal $\mu_i$ close to the aligned motion.

To estimate what $\mu_i$ would do here, the effect predictor combines $W_t$ and $E_i$ with the mean and final commands of $\mu_i$ and its mean absolute change between steps.
Two reaches with similar recorded effects can thus receive different predictions $\widehat E_{t,i}$ when their adjusted endpoints differ.
We compare this prediction to the same $r_t$ used for search and select
\begin{equation}
 i^\star=\arg\max_{i\in\mathcal I_t}
 \bigl[\ell^{\rm rank}_{t,i}+
 \lambda_c\kappa(\widehat E_{t,i},r_t)+b_{t,i}\bigr].
 \label{eq:selection}
\end{equation}
Here $\ell^{\rm rank}_{t,i}$ scores contextual fit and $b_{t,i}$ favors nearby successors in the last selected demonstration.
The compatibility term $\kappa_i=\kappa(\widehat E_{t,i},r_t)$ combines cosine similarity with a penalty on the absolute log ratio of the two feature norms, scaled together by $\lambda_c$.
Among equally well aligned predictions, it favors the one closest to the required magnitude.

\subsection{Gated Action Generation}
\label{sec:reuse}

A proposal can win by a wide margin even when every candidate is a poor fit.
To estimate how closely the winner agrees with demonstrated behavior, a learned score $\alpha_t$ combines confidence in the ranking with effect compatibility, correction size, and recent repetition.
We convert $\alpha_t$ into a gate $g_t\in[0,1]$ by discounting repeated selections that yield little visual progress and setting the gate to zero for ineligible proposals (Appendix~\ref{app:gate_details}).
For an empty set, we skip selection and set $g_t=0$.

\paragraph{One gate controls both inputs.}
The selected event can shift the initial sample toward the proposed motion and condition its subsequent refinement.
Resetting only the sample would leave the decoder free to follow the same event through its context.
We couple the flow source $z_t$ and context $C_t$ through a single gate,
\begin{equation}
 \begin{aligned}
 z_t &=(1-g_t)\epsilon+g_t(\mu_{i^\star}+\sigma_{\min}\epsilon),\\
 C_t &=C_t^0+\operatorname{sg}(g_t)\Delta C_{i^\star},
 \qquad \epsilon\sim\mathcal N(0,I).
 \end{aligned}
 \label{eq:source}
\end{equation}
The base context $C_t^0$ contains the decoder's native inputs, cached visual keys and values, projected episode tokens $R_t$, and zeroed action slots.
We read $G$ again with the same episode inputs, now including the selected event's starting features and spatial change.
Subtracting the first projected read from the second isolates the change in context induced by that event.
This difference and the event's action and effect tokens form $\Delta C_{i^\star}$. In the plate example, this separation lets the policy withdraw a misplaced reach while retaining the pickup that identifies the destination.
The operator $\operatorname{sg}$ preserves the forward value and stops gradients.

\paragraph{Refine and execute.}
Action DiT~\citep{peebles2023dit} integrates the velocity field from $x_1=z_t$ to the action chunk $A_t=x_0$ with $C_t$ fixed.
As $g_t$ increases, the center of the source moves toward $\mu_{i^\star}$ and its noise scale decreases from $1$ to $\sigma_{\min}=0.2$.
The event also contributes more to the context used at every velocity update.
At $g_t=0$, both inputs reduce to $(\epsilon,C_t^0)$.
With this gate fixed at zero, replacing the retrieved events leaves every solver step unchanged for fixed episode inputs, parameters, masks, noise, and solver schedule.
After mapping normalized actions back to control coordinates, the robot executes a prefix of $A_t$ and updates $\mathcal M_t$ from executed commands and observed feedback.

\subsection{Learning from Offline Demonstrations}
\label{sec:learning}

Each training window supplies a demonstrated action chunk $A_t^\star$ and, when the endpoint is observed, an effect $E_t^\star$ computed with the bank's feature map.
We reconstruct history from the preceding observations and commands, exclude the query episode and exact visual duplicates, and search with the predicted $r_t$.
The future observation supplies a training target, keeping the retrieval query dependent only on information available at execution time.
We jointly train generation and reuse with
\begin{equation}
 \mathcal L=\mathcal L_{\rm flow}+0.05\,\mathcal L_{\rm reuse}.
 \label{eq:loss}
\end{equation}

\paragraph{Supervise both comparisons.}
The reuse objective aligns projected visual features with the frozen encoder and trains $r_t$ to predict $E_t^\star$.
For every stored effect, Cauchy--Schwarz gives
\[
 |D_i-\cos(E_t^\star,E_i)|
 \leq\sqrt{2\bigl(1-\cos(r_t,E_t^\star)\bigr)}.
\]
Thus a single direction loss bounds the error in every effect score relative to a search using the demonstrated change.
For the second comparison, the demonstration reveals the outcome of the executed action in the query scene.
We train the effect predictor on this observed transition and use $E_t^\star$ to regularize the predictions for retrieved actions.
Candidates whose aligned actions and recorded effects better match the demonstration receive more weight in both this regularizer and the adaptation loss.

\paragraph{Separate preference from reliance.}
The ranker learns a softmax preference from the errors of the aligned actions and recorded effects relative to the demonstration.
Adding the same error to every candidate leaves this preference unchanged, so two sets can have identical preferences even if one contains only poor motions.
To supervise $\alpha_t$, we measure the selected proposal's action and predicted effect errors \emph{after} adaptation.
The target decays exponentially with their weighted sum, independently of the other candidates.
A correction that brings the proposal closer to the demonstration can therefore raise the reliance target even if its rank stays the same.
Empty and deliberately mismatched sets receive a zero gate target, so the generator learns to act using its base context $C_t^0$.

\paragraph{Learn refinement.}
For flow time $\sigma\in[0,1]$, we train by flow matching~\citep{lipman2023flowmatching,liu2023rectifiedflow} along $x_\sigma=(1-\sigma)A_t^\star+\sigma\operatorname{sg}(z_t)$ with target velocity $\operatorname{sg}(z_t)-A_t^\star$.
During training, a separate video pass predicts recorded future observations.
The action and video losses together form $\mathcal L_{\rm flow}$, with the supervision for reuse detailed in Appendix~\ref{app:learning_details}.

\section{Experiments}
\label{sec:experiments}
Can the policy retrieve a useful motion that visual search misses? How does it act when even the best match is a poor guide?
We combine complete tasks with controlled executions from fixed states to trace how each decision affects the next motion.

\subsection{Benchmark Performance}
\label{sec:protocol}
\label{sec:benchmark_results}

We train one policy per control interface, sharing a fixed demonstration bank across all tasks within each benchmark.
We evaluate 40 LIBERO tasks with 50 rollouts each and nine RMBench tasks with 100 each~\citep{liu2023libero,chen2026rmbench}.
Retrieval and action generation use the observations and instruction without explicit task IDs. We report task-averaged success, including all failures (Appendix~\ref{app:protocols}).

\begin{table}[!t]
\centering
\small
\setlength{\tabcolsep}{10.5pt}
\caption{\textbf{LIBERO success rates (\%).} One \method{} policy covers all 40 tasks. Reference methods follow their published protocols. Bold and underlining mark the best and second-best values, including ties.}
\label{tab:libero}
\label{tab:main}
\begin{tabularx}{\linewidth}{Xccccc}
\toprule
\theadrow
\thdr{Method} & \thdr{Spatial $\uparrow$} & \thdr{Object $\uparrow$} & \thdr{Goal $\uparrow$} & \thdr{Long $\uparrow$} & \thdr{Avg. $\uparrow$} \\
\midrule
$\pi_0$~\citep{black2025pi0} & 96.8 & 98.8 & 95.8 & 85.2 & 94.1 \\
$\pi_{0.5}$~\citep{intelligence2025pi05} & 98.8 & 98.2 & 98.0 & 92.4 & 96.9 \\
Motus~\citep{bi2025motus} & 96.8 & \underline{99.8} & 96.6 & 97.6 & 97.7 \\
HiMem-WAM~\citep{sun2026himem} & 98.2 & \underline{99.8} & \underline{98.4} & 94.5 & 97.7 \\
Fast-WAM~\citep{yuan2026fastwam} & 98.2 & \textbf{100.0} & 97.0 & 95.2 & 97.6 \\
LingBot-VA~\citep{li2026lingbotva} & 98.5 & 99.6 & 97.2 & \underline{98.5} & 98.5 \\
WLA-0~\citep{yang2026wla} & \underline{99.0} & \textbf{100.0} & 97.8 & 97.6 & \underline{98.6} \\
\midrule
\rowcolor{blue!7}
\method{} & \textbf{99.2} & \textbf{100.0} & \textbf{99.2} & \textbf{98.8} & \textbf{\libscore} \\
\bottomrule
\end{tabularx}
\end{table}

\begin{table}[!t]
\centering
\small
\setlength{\tabcolsep}{4pt}
\renewcommand{\arraystretch}{1.08}
\caption{\textbf{RMBench success rates (\%).} One \method{} policy covers all nine tasks. TMC denotes task memory complexity and VA denotes visual anchors. Dashes mark unavailable scores. Appendix~\ref{app:baseline_sources} lists reference sources.}
\label{tab:rmbench}
\begin{tabularx}{\linewidth}{Xc*{7}{c}>{\columncolor{blue!7}}c}
\toprule
\theadrow
& & \multicolumn{8}{c}{\cellcolor{GndEarthPaper}\tgroup{Success rate (\%) $\uparrow$}} \\
\cmidrule(lr){3-10}
\theadrow
& & & \thdr{Fast-} & \thdr{HiMem-} & \thdr{DIM-} & \thdr{EventVLA} & \thdr{Memory-} & & \cellcolor{GndEarthPaper}\thdr{\method{}} \\
\theadrow
\multirow[c]{-3}{=}{\thdr{Task}} & \multirow[c]{-3}{*}{\thdr{TMC}} & \multirow[c]{-2}{*}{\thdr{$\pi_{0.5}$}} & \thdr{WAM} & \thdr{WAM} & \thdr{WAM} & \thdr{(VA)} & \thdr{WAM} & \multirow[c]{-2}{*}{\thdr{WLA-0}} & \cellcolor{GndEarthPaper}\thdr{(Ours)} \\
\midrule
Observe and Pick Up & $M(1)$ & 9 & 0 & \underline{28} & 13 & 21 & 27 & \textendash{} & \textbf{33} \\
Rearrange Blocks & $M(1)$ & 13 & 0 & 33 & \underline{99} & 96 & \textbf{100} & \textendash{} & \textbf{100} \\
Put Back Block & $M(1)$ & 11 & 0 & 32 & \underline{98} & 95 & \textbf{100} & \textendash{} & \textbf{100} \\
Swap Blocks & $M(1)$ & 24 & 0 & 38 & \underline{96} & \underline{96} & \textbf{100} & \textendash{} & \textbf{100} \\
Swap T & $M(1)$ & 15 & 7 & 27 & \textbf{97} & 87 & \underline{94} & \textendash{} & \textbf{97} \\
\textbf{Average} & $M(1)$ & 14.4 & 1.4 & 31.6 & 80.6 & 79.0 & \underline{84.2} & \textendash{} & \textbf{86.0} \\
\midrule
Battery Try & $M(n)$ & 16 & 20 & 28 & \underline{48} & 35 & 41 & 45 & \textbf{65} \\
Blocks Ranking Try & $M(n)$ & 6 & 26 & 24 & \underline{87} & 81 & \textbf{100} & 23 & \textbf{100} \\
Cover Blocks & $M(n)$ & 0 & 0 & 19 & 56 & \underline{97} & \textbf{98} & 84 & 96 \\
Press Button & $M(n)$ & 0 & 0 & 8 & 34 & 3 & \underline{87} & 74 & \textbf{88} \\
\textbf{Average} & $M(n)$ & 5.5 & 11.5 & 19.8 & 56.3 & 54.0 & \underline{81.5} & 56.5 & \textbf{87.3} \\
\midrule
\textbf{Total Average} & \textendash{} & 10.4 & 5.9 & 26.3 & 69.8 & 67.8 & \underline{83.0} & \textendash{} & \textbf{\rmscore} \\
\bottomrule
\end{tabularx}
\end{table}

\paragraph{Sharing experience across tasks.}
\method{} reaches \libscore\% on LIBERO and at least 98.8\% in every suite (Table~\ref{tab:libero}).
On Long, where several manipulations must succeed in sequence, its 98.8\% exceeds WLA-0 by 1.2 points.
With 50 demonstrations per RMBench task, a single \method{} policy matches or exceeds the best reported score on eight of nine tasks and averages \rmscore\%, 3.6 percentage points above MemoryWAM~\citep{yang2026memorywam} (Table~\ref{tab:rmbench}).

The advantage over MemoryWAM grows from 1.8 points on tasks requiring one past observation to 5.8 on those requiring several ($87.3\%$ vs.\ $81.5\%$).
The largest gain occurs on Battery Try (BT), where success rises from 41\% to 65\%.
After a failed insertion, the battery may look unchanged even though feedback rules out repeating the same motion.
This makes BT a useful test of when history enters the decision. If retrieval returns only variants of the failed attempt, even an accurate ranker has no alternative to select.

\subsection{Which Experiences Reach the Policy?}
\label{sec:ablations}

\begin{table}[!t]
\centering
\small
\renewcommand{\arraystretch}{1.09}
\setlength{\tabcolsep}{2pt}
\begin{minipage}[t]{0.484\linewidth}
\centering
\caption{\textbf{Both designs increase success (\%).} Each policy runs 50 paired starts per task with the expanded bank. Gain is \method{} minus each row in points.}
\label{tab:design}
\setlength{\tabcolsep}{4.0pt}
\begin{tabularx}{\linewidth}{Xcccccc}
\toprule
\theadrow
\thdr{Policy} & \thdr{PBB} & \thdr{RB} & \thdr{PB} & \thdr{BT} & \thdr{Mean} & \thdr{Gain}\\
\midrule
Visual-R & 94 & 88 & 78 & 52 & 78.0 & $+9.5$\\
Static-R & 96 & 90 & 82 & 56 & 81.0 & $+6.5$\\
\rowcolor{blue!7}
\method{} & \textbf{100} & \textbf{98} & \textbf{86} & \textbf{66} & \textbf{87.5} & \textemdash{}\\
\bottomrule
\end{tabularx}
\end{minipage}\hfill
\begin{minipage}[t]{0.484\linewidth}
\centering
\caption{\textbf{Retrieval and selection.} Rates (\%) on 120 fixed states. Coverage requires a useful action in the pool. A hit requires selecting one. Both joint rows use the same pool.}
\label{tab:selection}
\setlength{\tabcolsep}{2.4pt}
\begin{tabularx}{\linewidth}{>{\raggedright\arraybackslash}Xlccc}
\toprule
\theadrow
\thdr{Pool} & \thdr{Score} & \thdr{Coverage} & \thdr{Hit $|$ covered} & \thdr{Hit, all}\\
\midrule
Visual & Predicted & 41.67 & 66.00 & 27.50\\
Joint & Recorded & \textbf{54.17} & 52.31 & 28.33\\
\rowcolor{blue!7}
Joint & Predicted & \textbf{54.17} & \textbf{69.23} & \textbf{37.50}\\
\bottomrule
\end{tabularx}
\end{minipage}
\end{table}

\paragraph{Retrieval and reliance both improve task success.}
We train two variants independently on all nine tasks.
Visual-R retrieves by visual similarity throughout training and evaluation, retaining the effect predictor and ranker.
Static-R fixes the raw reliance score at 0.50 while keeping eligibility checks and repetition discounts.
After expanding the bank with demonstrations from other tasks, we test whether the policies remember a location in Put Back Block (PBB), switch targets in Rearrange Blocks (RB), count presses in Press Button (PB), and respond to feedback in BT (Appendix~\ref{app:shared_ablation}).

\method{} completes 175 of 200 trials, 19 more than Visual-R and 13 more than Static-R (Table~\ref{tab:design}).
The gains span all four tasks, with 12 and eight additional successes across PBB, RB and PB.
Visual-R already scores the effects of retrieved motions, so the gain over Visual-R shows why the forecast matters when forming the shortlist. The gain over Static-R shows that even among eligible motions, some deserve more influence on generation than others.

\paragraph{A useful action must first enter the shortlist.}
We restore 120 states and execute each adapted proposal for up to 32 commands to measure task progress before refinement (Appendix~\ref{app:shared_queries}).
Holding the policy fixed, we compare visual top-32 search with Eq.~\eqref{eq:retrieval}, which keeps 24 visual neighbors and lets the required change influence the remaining eight places.
Joint search finds a useful action in 19 states missed by visual search and loses coverage in four (Table~\ref{tab:selection}).
With scoring fixed, hits rise from 33 to 45.
In 15 of the 19 newly covered states, the selector picks a useful action (Table~\ref{tab:coverage_split}). One third of all hits thus come from states where even a perfect ranker could find no useful action among the visual neighbors.

\begin{table}[!t]
\centering
\small
\renewcommand{\arraystretch}{1.09}
\setlength{\tabcolsep}{2pt}
\begin{minipage}[t]{0.484\linewidth}
\centering
\caption{\textbf{Distinguishing actions within a scene.} Centered MSE and pairwise order agreement use observed effects. Top-1 measures progress when ranking by compatibility alone.}
\label{tab:effect_main}
\setlength{\tabcolsep}{2.6pt}
\begin{tabularx}{\linewidth}{>{\raggedright\arraybackslash}Xccc}
\toprule
\theadrow
\thdr{Effect estimate} & \thdr{MSE $\downarrow$} & \thdr{Order (\%) $\uparrow$} & \thdr{Top-1 (\%) $\uparrow$}\\
\midrule
Recorded & 0.040 & 45.4 & 22.50\\
Shuffled action & 0.035 & 54.2 & 24.17\\
\rowcolor{blue!7}
Predicted & \textbf{0.027} & \textbf{63.2} & \textbf{30.83}\\
\bottomrule
\end{tabularx}
\end{minipage}\hfill
\begin{minipage}[t]{0.484\linewidth}
\centering
\caption{\textbf{Generation preserves useful actions.} The raw proposal defines the same 75 failures and 45 successes for both rows. Repair and damage count changes in local progress.}
\label{tab:refine_main}
\setlength{\tabcolsep}{1.8pt}
\begin{tabularx}{\linewidth}{>{\raggedright\arraybackslash}Xccc}
\toprule
\theadrow
\thdr{Action} & \thdr{Repair $\uparrow$} & \thdr{Damage $\downarrow$} & \thdr{Progress (\%) $\uparrow$}\\
\midrule
Raw proposal & \textemdash{} & \textemdash{} & 37.50\\
Closed-I & 21/75 & 10/45 & 46.67\\
\rowcolor{blue!7}
\method{} & \textbf{25/75} & \textbf{3/45} & \textbf{55.83}\\
\bottomrule
\end{tabularx}
\end{minipage}
\end{table}

\begin{figure}[!t]
\centering
\includegraphics[width=\linewidth]{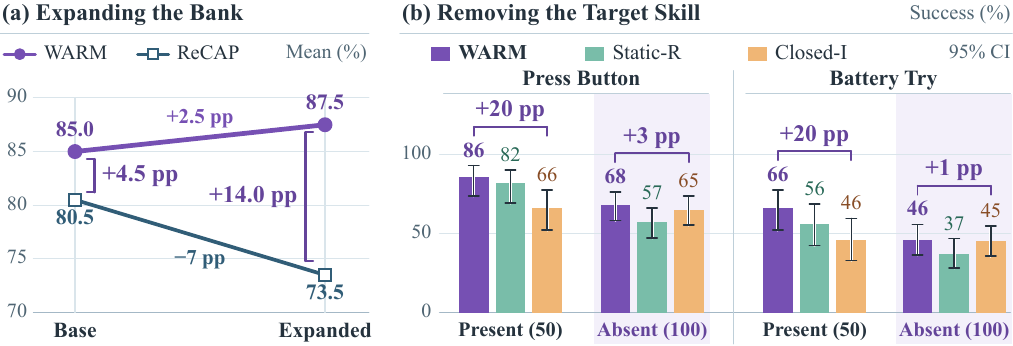}
\caption{\textbf{How bank composition affects success.} Brackets show \method{}'s gain in percentage points (pp) over ReCAP in (a) and Closed-I in (b).
(a) Mean success on four tasks with 50 paired starts per task. Labels along the lines show the change after expansion.
(b) Parentheses give the number of starts per policy. Whiskers show 95\% Wilson intervals for each success rate.}
\label{fig:bank_composition}
\end{figure}

\paragraph{Reassessing a motion in its new setting.}
With the joint shortlist fixed, we change only the effect used in the explicit comparison in Eq.~\eqref{eq:selection}.
Scoring by $E_i$ asks whether the demonstration achieved the required change from its original starting pose.
Scoring by $\widehat E_{t,i}$ asks whether the adapted action can achieve it from the current pose.
This second comparison raises hits from 34 to 45 on the same 65 covered states, a gain of 16.9 points conditional on coverage.
For example, two reaches may have ended at the same plate in past trials. After adaptation, one can still fall short. Comparing both predictions with $r_t$ lets the selector distinguish them.

\subsection{From Predicted Effects to Executed Actions}
\label{sec:candidate_results}

\paragraph{Different motions in the same scene.}
A predictor could anticipate the typical change in a scene yet give every motion the same score. To test whether it resolves differences between actions, we center effects within each state and compare predictions with the observed changes.
Predicted effects reduce centered error by about a third relative to recorded effects and raise agreement with the observed ordering from 45.4\% to 63.2\% (Table~\ref{tab:effect_main}).
Shuffling action summaries within each state lowers agreement to 54.2\%. With the scene and historical effects held fixed, this drop ties part of the ordering gain to the specific motion under consideration.

\vspace{-0.1cm}
\paragraph{What does the decoder preserve?}
We compare \method{} with Closed-I, which sets $g_t=0$ in both decoder inputs while retaining episode history, the noise draw, and the model weights (Eq.~\eqref{eq:source}).
Of 45 useful proposals, 42 still make progress after refinement with \method{}, compared with 35 under Closed-I (Table~\ref{tab:refine_main}).
Of the other 75, \method{} recovers 25 and Closed-I recovers 21.
Together these changes raise progress from 56 to 67 of 120 states. Preserving useful actions accounts for seven of the eleven extra cases of progress. The proposal acts as a revisable prior, giving refinement a direction to retain when it fits the scene and a starting point to correct when it falls short.

\vspace{-0.2cm}
\subsection{Natural Bank Expansion and Missing Skills}
\label{sec:experience_robustness}

\begin{figure}[!t]
\centering
\includegraphics[width=\linewidth]{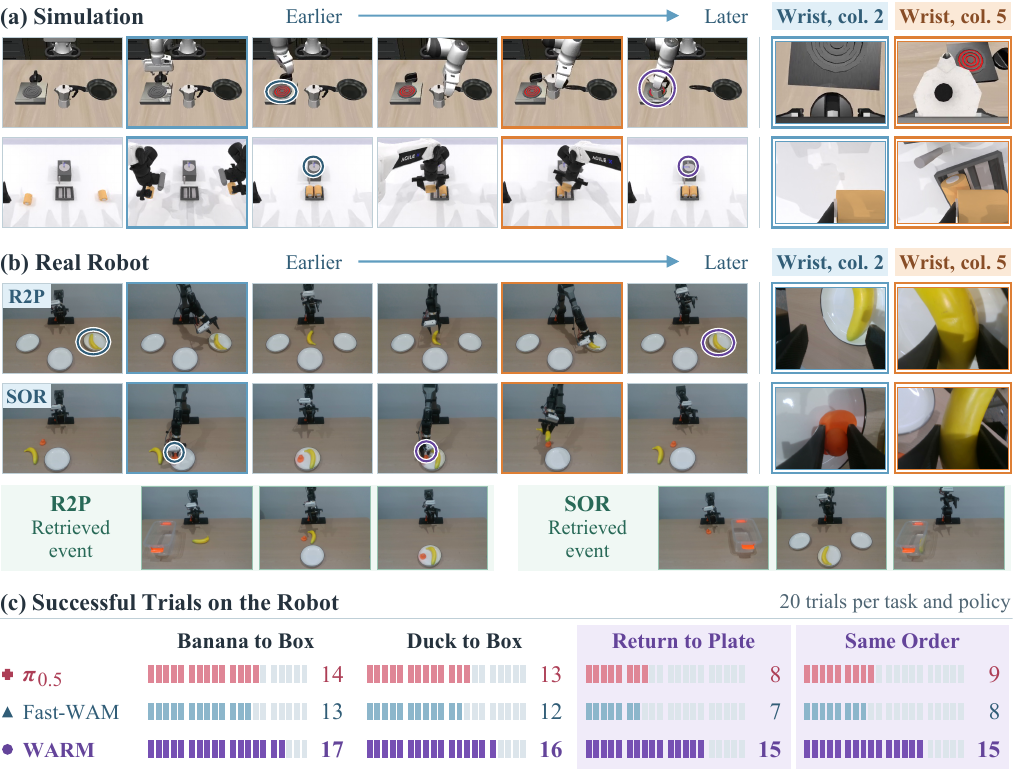}
\caption{\textbf{Simulation examples and real-robot performance.} (a) Turning on the stove and placing a moka pot in LIBERO-Long, and inserting and reorienting two batteries in RMBench.
(b) Return-to-Plate (R2P) and Same-Order Retrieval (SOR), with retrieved views from other tasks below.
Blue and orange borders pair columns 2 and 5 with the corresponding wrist views.
(c) Each filled mark represents one success in 20 physical trials per method and task.}
\label{fig:realworld}
\end{figure}

\paragraph{Adding demonstrations.}
Expanding a bank gives visually similar motions from other tasks a chance to compete with useful actions.
We freeze each policy and add the same compatible demonstrations to the indices of \method{} and ReCAP~\citep{park2026recap}.
On the same 200 starts, \method{} gains 2.5 percentage points while ReCAP loses 7.0 (Figure~\ref{fig:bank_composition}a), widening the gap from 4.5 to 14.0 points (Table~\ref{tab:expansion_counts}).
Table~\ref{tab:selection} suggests how \method{} benefits from the added variety. A recorded effect can bring a motion into the shortlist even when its starting view differs. Predicting its effect after adaptation lets the selector check whether it still fits the current scene.

\vspace{-0.2cm}
\paragraph{Removing the target skill.}
A ranker always has a winner when the pool is nonempty, even if the bank lacks the required skill.
We remove button presses or battery alignment and insertion across all source tasks, leaving other motions available (Figure~\ref{fig:bank_composition}b).
With the skill present, \method{} gains 20 points over Closed-I on each task.
After removal, \method{} stays within three points of Closed-I on both tasks and exceeds Static-R by 11 points on PB and 9 on BT (Table~\ref{tab:shared_skills}).
This pattern fits the separation between preference and reliance in Section~\ref{sec:reuse}. On PB, for example, the decoder retains evidence of completed presses even when it sets aside the highest-ranked motion.

\vspace{-0.2cm}
\subsection{Physical Manipulation and Inference Cost}
\label{sec:realworld}

\paragraph{Remembering destinations and order.}
Across four physical tasks with task-aware retrieval, \method{} completes 63 of 80 trials (Figure~\ref{fig:realworld}c).
Its largest gains occur when the same final arrangement admits different correct actions.
In Return-to-Plate (R2P), the earlier pickup identifies the destination once the banana reaches a common staging area.
In Same-Order Retrieval (SOR), the order of placement determines which object to retrieve first even when final positions coincide.
\method{} succeeds in 15 of 20 trials on each task, gaining seven and six successes over the strongest baseline.
Figure~\ref{fig:realworld}b pairs the executed sequences with events retrieved from other tasks. A stored reach can help move a familiar object, but only the current episode identifies its original plate or its place in the retrieval order (Appendix~\ref{app:realworld}).

\vspace{-0.1cm}

\paragraph{Cost of replanning.}
We profile the Full and Pooled controls after 8,000 updates on 100 recorded PB inputs using one H100 (Appendices~\ref{app:recorded_cost} and~\ref{app:matched_cost}).
Median replanning time is 473.4\,ms for Full and 366.3\,ms for the Fast-WAM release. Full allocates 0.31\,GiB more memory.
With retrieval workload matched, Full and Pooled differ by less than 1\% in both median and p95 latency. The same checkpoints average 69.0\% and 56.5\% success on PB and BT, a 12.5-point advantage for Full (Appendix~\ref{app:matched_success_validation}).

\FloatBarrier
\section{Conclusion}
\label{sec:conclusion}
\method{} uses the history of the current episode to determine which prior actions merit consideration and how strongly they should guide a new motion.
A single forecast of the required change connects what an action accomplished in a demonstration to what it could accomplish after adaptation.
Because the policy learns reliance separately from ranking, it can draw on a useful motion or set it aside while retaining its own interaction history.
This separation is especially useful when a familiar scene admits several actions and earlier events determine which one advances the task.

\bibliographystyle{plainnat}
\bibliography{references}

\appendix
\begingroup
\renewcommand{\theHequation}{appA.\arabic{equation}}
\section{Recall and Training Details}
\label{app:contracts}
\label{app:memory_details}
\begingroup
\renewcommand{\theequation}{A.\arabic{equation}}
\setcounter{equation}{0}

\paragraph{History and demonstration bank.}
We record gripper, motion direction, or visual changes above a threshold set by recent history.
At capacity, we merge similar adjacent records and protect the first and latest views.
The bank stores complete $H=32$ command windows sampled from training demonstrations at regular intervals, trajectory ends, interaction peaks, and gripper transitions.

\begin{figure}[H]
\centering
\begin{minipage}[c]{0.48148\linewidth}
\centering
\includegraphics[width=\linewidth]{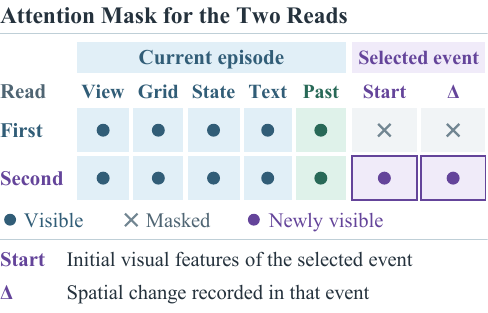}
\end{minipage}\hfill
\begin{minipage}[c]{0.48148\linewidth}
\caption{\textbf{What the two attention reads can see.} The first read uses the current view and spatial features, robot state, instruction and episode history. Only the second read can also use the selected event's starting features and recorded spatial change. Columns group inputs by source. The mask shows visibility, independent of the gate that scales the event's contribution to generation.}
\label{fig:read_mask}
\end{minipage}
\end{figure}

\paragraph{Observed effects.}
\label{app:effect_repr}
Frozen DINOv2~\citep{oquab2024dinov2} provides a unit visual key and a $2\times2$ grid $\Phi(o)$.
For a window starting at $s$, let $S^-=\Phi(o_s)$ and $\Delta S=\Phi(o_{s+H})-S^-$.
Stored effects $E_i$ and targets $E_t^\star$ use the same map,
\begin{equation}
 E=\sum_{j=1}^{4}\omega_j(\Delta S_j+0.05S^-_j),\qquad
 \omega_j\propto\|\Delta S_j\|_2^2/d_s+\epsilon_p,\qquad
 \sum_{j=1}^4\omega_j=1 .
 \label{eq:effect_pooling}
\end{equation}
Weights favor cells with larger changes. The residual preserves starting context, $d_s$ is the feature width, and $\epsilon_p>0$ stabilizes pooling.
We floor norms at $10^{-6}$ in cosines and increase $\beta$ linearly from zero to a shared development-set value over the first 5\% of training updates. At $\beta=0$, fixed tie breaking recovers visual top-$K$ retrieval.

\paragraph{Adaptation and selection.}
\label{app:gate_details}
For absolute joint commands with compatible coordinates, we shift arm targets by the current minus recorded starting joint state, preserving other commands.
Given normalized aligned actions $A_i^w$ and timing $\tau_i$ (window position and gripper transitions), we compute
\begin{equation}
 \mu_i=A_i^w+0.25\tanh f_A(A_i^w,\tau_i,W_t,R_t,q_t,\ell),\qquad
 \widehat E_{t,i}=f_E(\operatorname{stats}(\mu_i),E_i,\operatorname{pool}(W_t)).
 \label{eq:adapter}
\end{equation}
The summary includes the mean command, final command, and mean absolute stepwise change.
The ranker uses current and stored features, history, action summaries, effects, and timing.
We use $\kappa(a,b)=\cos(a,b)-0.25\left|\log[(\|a\|+10^{-6})/(\|b\|+10^{-6})]\right|$.
Within the active demonstration, $b_{t,i}$ favors nearby successors and penalizes repetitions and earlier events.

\paragraph{Reliance.}
A temperature-scaled softmax over Eq.~\eqref{eq:selection} supplies the top probability, its margin over the runner-up, and normalized entropy.
The gate also reads compatibility, correction size, and recency-weighted repetition without visual progress $\zeta_t$.
We set $g_t=\chi_t\alpha_t\exp(-\lambda_\zeta\zeta_t)$ with decay $\lambda_\zeta\geq0$.
The mask $\chi_t$ vanishes for empty sets, invalid continuation, excessive repetition, or, at deployment, $\alpha_t<0.15$.
With $g_t$ fixed at zero, Eq.~\eqref{eq:source} fixes both inputs independently of the bank. Identical iterates then follow by induction under the conditions of Section~\ref{sec:reuse}.

\paragraph{Targets and losses.}
\label{app:learning_details}
Write $e_\lambda(A,E)=d_A(A,A_t^\star)+\lambda d_E(E,E_t^\star)$ using mean squared errors over valid action coordinates and effect features, respectively.
We omit the second term for missing endpoints.
With weights $\lambda_E,\lambda_g$ and temperatures $\tau_u,\tau_g>0$, the detached targets are
\begin{equation}
 y_i=\operatorname{softmax}_i[-e_{\lambda_E}(A_i^w,E_i)/\tau_u],\qquad
 y_t^g=\exp[-e_{\lambda_g}(\mu_{i^\star},\widehat E_{t,i^\star})/\tau_g].
 \label{eq:targets}
\end{equation}
Let $s(a,b)$ be $1-\cos(a,b)$ plus $0.25$ times the smooth L1 loss between $\log(1+\|a\|)$ and $\log(1+\|b\|)$.
We average terms over eligible examples and sum the following contributions to $\mathcal L_{\rm reuse}$.
\par\smallskip
\noindent\begin{tabularx}{\linewidth}{lX}
\toprule
\theadrow
\thdr{Role} & \thdr{Contribution}\\
\midrule
Reference & Cellwise cosine loss between projected $W_t$ and $\Phi(o_t)$, plus $s(r_t,E_t^\star)$\\
Proposals & $\sum_i y_i d_A(\mu_i,A_t^\star)$ plus the effect loss\\
Selection and reliance & $2\,\mathrm{KL}(y\parallel\operatorname{softmax}(\ell^{\rm rank}_{t,\cdot}))+\mathrm{BCE}(\alpha_t,y_t^g)$\\
\bottomrule
\end{tabularx}
\par\smallskip
\noindent The effect loss equally weights $\mathcal L_{\rm fact}=s(f_E(\operatorname{stats}(A_t^\star),0,\operatorname{pool}(W_t)),\allowbreak E_t^\star)$ and $\mathcal L_{\rm cand}=\sum_i y_i s(\widehat E_{t,i},E_t^\star)$, using the factual term alone when candidate supervision is unavailable. All terms targeting $E_t^\star$ require an observed endpoint.

\paragraph{Training paths.}
We mix ordinary retrieval, candidate dropout, empty sets, and hard negatives mined by demonstration disagreement.
For empty or forced-negative sets we use $y_t^g=g_t=0$ and skip adaptation and candidate regularization.
All nonempty sets train ranking. Discrete indices are detached while selected tokens retain gradients.
$\mathcal L_{\rm flow}$ sums weighted action-velocity MSE and video flow matching.
We update Action DiT, reuse modules, the state projection, and rank-16 adapters at video layers 9 and 19.
\endgroup
\setcounter{equation}{4}

\endgroup
\section{Experimental Details}
\label{app:protocols}

\subsection{Shared policies and benchmark comparisons}
\label{app:baseline_sources}
\label{app:contracts_shared}

\paragraph{Data and action interfaces.}
We separate source episodes before extracting windows. Training excludes the query episode and exact visual duplicates from retrieval. At evaluation we freeze each bank and reset recollection and the demonstration cursor at every episode boundary.
The LIBERO policy operates on two RGB views, relative end-effector commands and a gripper channel. We use 30 settling steps and binarize the gripper.
The RMBench policy receives head and wrist views ($240\times320$ per view) and 14-dimensional state and joint-control vectors in RoboTwin~\citep{chen2025robotwin2}. It predicts 32 commands, integrates the flow in ten Euler steps, and executes four commands before replanning.
We train a single RMBench policy jointly on all nine tasks for 12,500 optimizer updates.
Both policies search across tasks with compatible controls, reserving 24 visual neighbors and allocating eight slots by Eq.~\eqref{eq:retrieval}. Task labels identify evaluation groups and play no role in the search.

\paragraph{Scoring.}
We include timeouts, invalid actions and policy failures in the scheduled trials.
In the order of Table~\ref{tab:rmbench}, the nine episode limits are 250, 700, 500, 1,000, 600, 1,000, 3,500, 1,500 and 1,500 environment steps.
The LIBERO mean is $1{,}986/2{,}000$. On RMBench, \method{} completes 430 of 500 $M(1)$ trials and 349 of 400 $M(n)$ trials.
Weighting each task equally gives $779/900=86.56\%$ overall. Table~\ref{tab:reported_intervals} reports the counts and intervals by task.

\paragraph{References.}
We evaluate available releases under their documented protocols and use published scores for the remaining comparisons. Table~\ref{tab:app_baseline_sources} lists the reference versions. The MemoryWAM scores in Table~\ref{tab:rmbench} come from its published simulation study.
Across the eight tasks other than BT, the displayed rates average 89.25\% for \method{} and 88.25\% for MemoryWAM.
WLA-0 reports only the four $M(n)$ tasks. We retain EventVLA's published overall 67.8\%, whose rounded task scores average 67.9\%.

\begin{table}[H]
\centering\small
\caption{\textbf{Baseline references.} Versions and tables identify the benchmark sources; VA denotes EventVLA's visual-anchors setting.}
\label{tab:app_baseline_sources}
\begin{tabularx}{\linewidth}{p{0.14\linewidth}Xl}
\toprule
\theadrow
\thdr{Benchmark} & \thdr{Reference methods} & \thdr{Paper version / table} \\
\midrule
LIBERO & $\pi_0$, $\pi_{0.5}$, Motus, Fast-WAM & Fast-WAM v2, T2~\citep{yuan2026fastwam} \\
LIBERO & HiMem-WAM & v1, T2~\citep{sun2026himem} \\
LIBERO & LingBot-VA; WLA-0 & v2, T2; v1, T1~\citep{li2026lingbotva,yang2026wla} \\
RMBench & $\pi_{0.5}$, Fast-WAM, MemoryWAM & MemoryWAM v1, T1~\citep{yang2026memorywam} \\
RMBench & HiMem-WAM; DIM-WAM & v1, T1; v1, TII~\citep{sun2026himem,wang2026dimwam} \\
RMBench & EventVLA (VA); WLA-0 & v2, T8; v1, T2~\citep{yang2026eventvla,yang2026wla} \\
\bottomrule
\end{tabularx}
\end{table}

\subsection{Independent training and natural bank expansion}
\label{app:shared_ablation}

The base bank $\mathcal B_0$ contains 50 demonstrations per RMBench task. We freeze both policies and add the same compatible RoboTwin demonstrations from other tasks to form $\mathcal B_+$.
\method{} indexes state--action--effect events and ReCAP~\citep{park2026recap} indexes trajectories and segments. We pair the first 50 resets per task across conditions (Table~\ref{tab:expansion_counts}).

\begin{table}[H]
\centering\small
\caption{\textbf{The same four tasks before and after expansion.} The expanded \method{} total sums the results in Table~\ref{tab:design} ($50+49+43+33$). Change is expanded minus base success in points.}
\label{tab:expansion_counts}
\begin{tabularx}{0.86\linewidth}{l*{3}{>{\centering\arraybackslash}X}}
\toprule
\theadrow
\thdr{Policy} & \thdr{Base bank} & \thdr{Expanded bank} & \thdr{Change (pp)}\\
\midrule
ReCAP & $161/200$ & $147/200$ & $-7.0$\\
\method{} & $170/200$ & $175/200$ & $+2.5$\\
\bottomrule
\end{tabularx}
\end{table}

Visual-R uses $\beta=0$ throughout training and evaluation, retaining the effect predictor and explicit comparison.
Static-R substitutes $\alpha=0.50$ for the learned score during training and deployment. We fixed this value using the earlier development comparison in Appendix~\ref{app:rebuttal_gate}. Auxiliary supervision, eligibility checks and repetition discounts remain active, so the effective $g_t$ can still vary.
Table~\ref{tab:design} compares these independently trained policies on $\mathcal B_+$.

\subsection{Candidate execution at matched states}
\label{app:shared_queries}

\paragraph{State and progress.}
We take one state per episode, 30 each from PBB, RB, PB and BT. Half in each task follow the observation that resolves the next action and half lie near contact or feedback.
We restore the simulator, controller, random state, history and cursor before each branch.
We execute up to 32 commands without replanning and score progress at the current task stage.
For PBB we check a valid grasp or return toward the original pad, for RB a switch to the correct next block, for PB a move toward the correct button or a required press, and for BT an alignment or insertion consistent with feedback. Only the evaluator accesses simulator predicates.

\begin{table}[H]
\centering\small
\caption{\textbf{Where the 45 hits come from.} Rows partition the same 120 states by whether the visual and joint pools contain a useful adapted action. The last two columns use the full selector on the joint pool before refinement.}
\label{tab:coverage_split}
\begin{tabularx}{0.91\linewidth}{l*{3}{>{\raggedleft\arraybackslash}X}}
\toprule
\theadrow
\thdr{Useful action available in} & \thdr{States} & \thdr{Hits} & \thdr{Misses}\\
\midrule
Both pools & 46 & 30 & 16\\
Joint pool alone & 19 & 15 & 4\\
Visual pool alone & 4 & 0 & 4\\
Neither pool & 51 & 0 & 51\\
\midrule
All states & 120 & 45 & 75\\
\bottomrule
\end{tabularx}
\end{table}

\paragraph{Separating retrieval and scoring.}
We hold the \method{} policy and $\mathcal B_+$ fixed. Visual search sets $\beta=0$ at inference. This intervention keeps the weights of \method{}, whereas Visual-R in Table~\ref{tab:design} trains with visual retrieval.
The two pools share at least 24 events. We reuse an execution outcome only for identical commands from the same state.
Table~\ref{tab:coverage_split} gives 50 covered queries for visual search and 65 for joint search.
On the latter pool, replacing $\widehat E_{t,i}$ by $E_i$ only inside $\kappa$ in Eq.~\eqref{eq:selection} leaves the ranker and order bias intact.
Table~\ref{tab:selection} counts 33 visual hits with predicted scoring, 34 joint hits with recorded scoring and 45 joint hits with predicted scoring.

\begin{figure}[H]
\centering
\includegraphics[width=\linewidth]{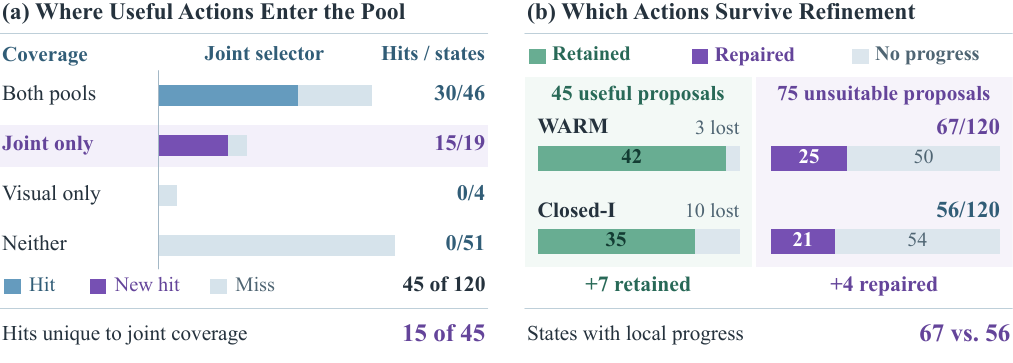}
\caption{\textbf{Local progress on the same 120 restored states.} (a) A pool covers a state if it contains a useful action. The joint selector succeeds in 15 of the 19 states covered only by joint retrieval.
(b) Refinement keeps seven more useful actions and repairs four more misses than Closed-I. Each state is evaluated for up to 32 commands without replanning.}
\label{fig:selection_progress}
\end{figure}

\paragraph{Observed effects and refinement.}
We compute observed effects from the initial and final views of candidates with complete endpoints, using the same feature map as the bank.
For each query we subtract the candidate mean separately from estimated and observed effects before measuring mean squared error. Order compares pairwise rankings by $\kappa$ against the ranking from observed effects, omitting observed ties and giving half credit for predicted ties. We average within each query before averaging across queries with valid pairs.
We shuffle action summaries within each query while preserving the scene and the recorded effect inputs.
Compatibility alone selects a useful action on 27, 29 and 37 of 120 queries for recorded, shuffled and predicted effects, respectively (Table~\ref{tab:effect_main}).
With the full selector, we use the 45 hits and 75 misses to define the two groups in Table~\ref{tab:refine_main} and Figure~\ref{fig:selection_progress}. The decoder and Closed-I share the same history, noise and integration schedule. Their respective progress counts are $45-3+25=67$ and $45-10+21=56$.

\subsection{Skill removal and generation with the gate closed}
\label{app:missing_skill_validation}
We remove the target skill across all source tasks in $\mathcal B_+$, including overlapping windows and successor links, and leave the rest of the bank available. The policy receives no indicator of which skill was removed.
Closed-I sets $g_t=0$ at every replan, retaining the current observation and episode history. We use its first 50 starts for the intact bank and all 100 for the skill removal comparison.

\begin{table}[H]
\centering\small
\caption{\textbf{Success counts underlying Figure~\ref{fig:bank_composition}b.} Each difference compares policies on the same starts within a row. The two differences are in percentage points.}
\label{tab:shared_skills}
\setlength{\tabcolsep}{7.5pt}
\begin{tabularx}{\linewidth}{lXccccc}
\toprule
\theadrow
\thdr{Task} & \thdr{Skill} & \thdr{\method{}} & \thdr{Static-R} & \thdr{Closed-I} & \thdr{\method{} $-$ Static-R} & \thdr{\method{} $-$ Closed-I}\\
\midrule
PB & Present & 43/50 & 41/50 & 33/50 & $+4$ & $+20$\\
PB & Absent & 68/100 & 57/100 & 65/100 & $+11$ & $+3$\\
BT & Present & 33/50 & 28/50 & 23/50 & $+10$ & $+20$\\
BT & Absent & 46/100 & 37/100 & 45/100 & $+9$ & $+1$\\
\bottomrule
\end{tabularx}
\end{table}

\subsection{Additional control configurations}
\label{app:aux_settings}

The benchmark policies in Tables~\ref{tab:libero} and~\ref{tab:rmbench} search across tasks without task IDs. Two additional sets of comparisons isolate the roles of individual components and measure inference cost.

\paragraph{Task-aware controls.}
The controls in Table~\ref{tab:ablation} favor same-task events by concatenating a unit visual embedding with a one-hot task vector and normalizing the result. Other tasks remain eligible.
We train one specialist per RMBench task and seed. For the four $M(n)$ specialists, we average the four spatial changes and combine rank with compatibility at zero order bias.

\paragraph{Matched shared policies.}
We train Full and Pooled for 8,000 updates each with the same retrieval protocol and weighted effect descriptors. We measure latency and task success on the same pair of checkpoints (Tables~\ref{tab:matched_recorded_cost} and~\ref{tab:matched_success_validation}).

\paragraph{Interfaces.}
The LIBERO control uses two $224\times224$ views, seven action and eight state coordinates, and executes ten commands per replan. The RMBench specialists use one head and two wrist views at $240\times320$, 14 action and 14 state coordinates, and a four-command prefix. The regular bank strides are 32 and four, respectively.
The full LIBERO control in Table~\ref{tab:ablation} averages 98.7\% across suites (98.5\% Spatial, 100.0\% Object, 98.6\% Goal and 97.8\% Long). Table~\ref{tab:reported_intervals} reports one fixed RMBench specialist per task, averaging 83.9\%.
All controls use episode-disjoint splits and training-only banks. We initialize the backbone from Fast-WAM~\citep{yuan2026fastwam} and update the components specified in Appendix~\ref{app:learning_details}.

\begin{table}[H]
\centering\small
\caption{\textbf{Training and deployment settings.} The specialist budgets apply to the task-aware controls. Appendix~\ref{app:baseline_sources} describes the benchmark policies and Appendix~\ref{app:matched_cost} the matched controls.}
\label{tab:app_run_settings}
\begin{tabularx}{\linewidth}{p{0.25\linewidth}X}
\toprule
\theadrow
\thdr{Component} & \thdr{Configuration} \\
\midrule
Training and selection & AdamW with $(\beta_1,\beta_2)=(0.9,0.95)$; 5\% linear warm-up and cosine decay to 1\% of peak learning rate. Peak learning rate is $10^{-4}$ for LIBERO and the four audited RMBench specialist runs; weight decay 0.01, BF16, and gradient clipping 1.0. The four specialists use batch $8\times4\times4=128$ across four H100s, with 12,000 updates for Battery Try, Press Button, and Cover Blocks, and 14,000 for Blocks Ranking Try. Checkpoints are selected on development data and frozen before test evaluation. \\
Recollection and retrieval & Episode-disjoint retrieval from training-only banks. LIBERO uses six retained events and two action summaries; RMBench task profiles span 6--20 events and 2--8 summaries. The write-threshold range is $[0.08,0.85]$. Retrieval uses $K=32$ for most task profiles and $K=16$ for Observe and Pick Up; the shared-policy cursor forward window is 256 steps with expiry after three null steps. \\
Objectives and admission & Ranking weight 0.10; bridge, requirement, effect, gate, and adaptation weights 0.05 each; video/action flow weights 1.0 each. We use $\rho=0.25$, $\sigma_{\min}=0.2$, magnitude weight 0.25; the shared-policy admission threshold is 0.15. Normal/drop/null/hard-negative fractions are 0.50/0.125/0.125/0.25 for LIBERO and 0.60/0.10/0.10/0.20 for RMBench. The adapter uses $s_j=1$ in normalized action coordinates. \\
Generation and evaluation & Action horizon $H=32$ with ten Euler steps; the Observe and Pick Up task profile uses eight. Execution prefixes are ten commands for LIBERO and four for RMBench. We fix reset and sampling schedules and associate each score with its checkpoint and resolved configuration. \\
\bottomrule
\end{tabularx}
\end{table}

\paragraph{Baselines.}
We compare VLA, world--action, and memory-augmented policies.

(\uppercase\expandafter{\romannumeral 1}) \emph{VLA policies.}
$\pi_0$ combines a pretrained vision--language backbone with flow-matching action generation~\citep{black2025pi0}; $\pi_{0.5}$ extends this recipe through heterogeneous co-training and semantic subtask prediction~\citep{intelligence2025pi05}.
These baselines provide general-purpose references for visuomotor control and semantic task understanding.

(\uppercase\expandafter{\romannumeral 2}) \emph{World--action models.}
Motus integrates understanding, video, and action experts with motion-derived latent actions~\citep{bi2025motus}.
LingBot-VA jointly models video and actions autoregressively, retaining historical context through a KV cache and incorporating observed feedback~\citep{li2026lingbotva}.
Fast-WAM learns from video prediction and uses current-frame features to generate actions at inference~\citep{yuan2026fastwam}, providing our backbone reference.
WLA-0 combines subtask reasoning with dynamics-supervised actions; its optional test-time scaling scores sampled actions by imagined outcomes, while we use standard inference~\citep{yang2026wla}.

(\uppercase\expandafter{\romannumeral 3}) \emph{Memory-augmented policies.}
MemoryWAM combines recent frames, initial anchors, and compressed gist tokens in a persistent visual cache~\citep{yang2026memorywam}.
HiMem-WAM learns motion and skill latents, writes compact states at skill boundaries, and gates memory reading~\citep{sun2026himem}.
DIM-WAM retains diverse historical events in multiple banks and supervises task progress to condition video/action denoising~\citep{wang2026dimwam}.
EventVLA combines visual anchors with predicted event keyframes; its RMBench row uses the visual-anchors-only configuration, preserving initial and recent observations~\citep{yang2026eventvla}.

\subsection{Memory access and component controls}
\label{app:ablation_defs}
\label{app:semantics}
The first four variants in Table~\ref{tab:ablation} vary access to the current episode and to demonstrations.
The last two isolate the proposed starting distribution and explicit compatibility comparison under task-aware retrieval.
We use the same backbone and data partitions for all six variants and train each with three seeds.

\begin{table}[H]
\centering\small
\caption{\textbf{Controls for evidence access and generative reuse.} The first four entries test the two stores; the last two test experience-informed initialization and explicit consequence comparison.}
\label{tab:app_ablation_defs}
\begin{tabularx}{\linewidth}{p{0.29\linewidth}>{\raggedright\arraybackslash}X}
\toprule
\theadrow
\thdr{Variant} & \thdr{Change from the full control} \\
\midrule
Neither event store & Mask both stores; use Gaussian initialization and no candidate contribution, preserving current-state interfaces. \\
Recollection only & Disable repertoire retrieval and both candidate contributions, retaining current-episode evidence. \\
Repertoire only & Mask past observations, executed-action summaries, history-derived queries, repetition evidence, and continuity state. \\
Full control & Retain both sources, explicit comparison, and both candidate-injection paths. \\
\midrule
Gaussian source / context only & Set $z_t=\varepsilon_t$; preserve gated candidate conditioning. \\
Without explicit comparison & Remove $\kappa_i$ from selection and gate inputs; retain effect features, effect supervision, adaptation, and both paths. \\
\bottomrule
\end{tabularx}
\end{table}

\begin{table}[H]
\centering
\small
\setlength{\tabcolsep}{11pt}
\renewcommand{\arraystretch}{1.08}
\caption{\textbf{Component comparisons with task-aware retrieval (\%).} For each of three training seeds, we run 50 trials per LIBERO task and 100 per RMBench task. We average task success within each suite or memory group before averaging across seeds. Table~\ref{tab:app_ablation_defs} defines the variants.}
\label{tab:ablation}
\begin{tabularx}{\linewidth}{>{\raggedright\arraybackslash}Xcccc}
\toprule
\theadrow
 & \multicolumn{2}{c}{\tgroup{LIBERO}} & \multicolumn{2}{c}{\tgroup{RMBench}} \\
\cmidrule(lr){2-3}\cmidrule(lr){4-5}
\theadrow
\multirow[c]{-2}{=}{\thdr{Variant}} & \thdr{Avg. $\uparrow$} & \thdr{Long $\uparrow$} & \thdr{$M(1)$ $\uparrow$} & \thdr{$M(n)$ $\uparrow$} \\
\midrule
Neither event store & 97.8 & 95.1 & 2.4 & 14.7 \\
Situated recollection only & \underline{98.3} & 96.7 & 54.6 & 59.2 \\
Sensorimotor repertoire only & 98.1 & 96.2 & 48.9 & 51.8 \\
\rowcolor{blue!7}
Full control & \textbf{98.7} & \textbf{97.8} & \textbf{85.2} & \textbf{87.1} \\
\midrule
Gaussian source (context only) & 98.0 & \underline{97.3} & 76.8 & 79.5 \\
Without explicit comparison~$\kappa_i$ & 98.2 & 96.4 & \underline{77.6} & \underline{80.0} \\
\bottomrule

\end{tabularx}
\end{table}

Even with task identity guiding retrieval, comparing predicted effects with the required change raises success by 7.6 points on $M(1)$ and 7.1 on $M(n)$ (Table~\ref{tab:ablation}).
A task label can favor demonstrations of the right skill, but the policy still needs to decide which step fits the current episode.

\paragraph{Test consequence assessment under misleading retrieval.}
\label{app:distraction_protocol}
On Put Back Block and Press Button, Figure~\ref{fig:experience_distraction} compares the full task-aware control and the no-comparison variant under normal retrieval, random-event replacement, and similar-event replacement.
We target replacement of 50\% of candidate slots with intact training events.
Random donors come from the task/control space; similar donors also match visual pre-state features while differing in stage or effect evidence.
Each donor retains its own action, effect, timing, and provenance.
This preserves a coherent past interaction while changing its applicability to the current task, directly testing the role of effect--requirement comparison.

Both policies use the same reset schedule, donor-sampling rule, candidate count, and control budget; subsequent observations follow their respective executions.
Donor sampling is independent of policy acceptance and final success.
When a donor is unavailable, we retain the original slot; the 50\% setting therefore specifies the attempted candidate-slot replacement.
Privileged stage labels are used only to construct similar-event donors.
Candidate assessment against independently executed outcomes is specified in Appendix~\ref{app:effect_probes}.

\subsection{Metrics and Statistical Interpretation}
\label{app:evidence}

\paragraph{Task-balanced success.}
Let $Y_{mjrk}\in\{0,1\}$ indicate success for policy $m$ on trial $k$ of task $j$ in evaluation run $r$.
For $N_{jr}$ trials per task/run and $J$ tasks, define
\begin{equation}
 s_{mjr}=\frac{100}{N_{jr}}\sum_{k=1}^{N_{jr}}Y_{mjrk},\qquad
 S_{mr}=\frac1J\sum_{j=1}^J s_{mjr}.
 \label{eq:exp_macro_sr}
\end{equation}
The nine-task RMBench average weights the two groups by their task counts:
\begin{equation}
 \mathrm{SR}_{\mathrm{RMBench}}
 =\frac{5\mathrm{SR}_{M(1)}+4\mathrm{SR}_{M(n)}}9.
 \label{eq:exp_rmbench_weighting}
\end{equation}
We aggregate before rounding.
EventVLA's published total is 67.8\%; its displayed integer task scores re-average to 67.9\%, so Table~\ref{tab:rmbench} retains the source total.

\paragraph{Robustness across retrieval conditions.}
Figure~\ref{fig:experience_distraction}a reports the mean across five evaluation runs after averaging the two tasks within each run. Table~\ref{tab:app_distraction_tasks} reports task-level means and sample standard deviations over runs.
The recollection-only normal-condition result provides a common reference for the benefit of retrieval.
For the full control $W$, the no-comparison variant $N$, and condition $c$, define the performance drop $d_{mrc}$ and the advantage in retained robustness $\Gamma_c$:
\begin{equation}
 d_{mrc}=S_{mr,\mathrm{normal}}-S_{mrc},\qquad
 \Gamma_c=\frac15\sum_{r=1}^{5}(d_{Nrc}-d_{Wrc}).
 \label{eq:exp_paired_drop}
\end{equation}
Explicit comparison reduces the mean drop by $\Gamma_{\mathrm{random}}=7.3$ percentage points for random replacements and $\Gamma_{\mathrm{similar}}=20.3$ points for visually similar replacements.
The larger reduction for similar events motivates the task-level comparison in Appendix~\ref{app:fullresults}.

\paragraph{Statistical units.}
The five runs in Figure~\ref{fig:experience_distraction} and Table~\ref{tab:app_distraction_tasks} vary evaluation resets and sampling; the displayed SD measures variation across those runs.
They are distinct from independent training repetitions, and the 20-trial physical comparisons in Figure~\ref{fig:realworld}c are reported as observed success counts.

\section{Supplementary Controls and Physical Evaluation}
\label{app:additional_results}

The following studies use the separate configurations introduced in Appendix~\ref{app:aux_settings} and the physical controller in Appendix~\ref{app:realworld}.
The shared-policy retrieval and skill-removal comparisons in the main text use the states and banks in Appendices~\ref{app:shared_ablation}--\ref{app:missing_skill_validation}.

\subsection{Task-Level Robustness to Misleading Experience}
\label{app:fullresults}

\begin{figure}[H]
\centering
\includegraphics[width=\linewidth]{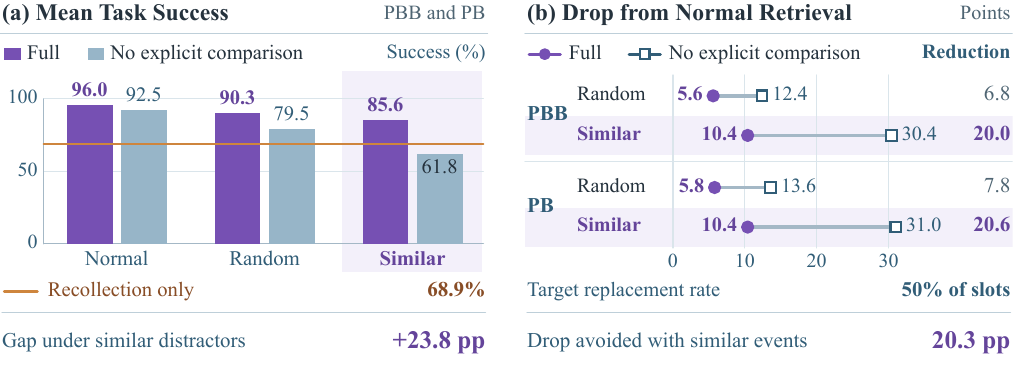}
\caption{\textbf{Comparing effects reduces the cost of misleading retrieval.} (a) Mean success on Put Back Block (PBB) and Press Button (PB) over five runs of 100 resets per task. (b) Each drop is measured from the corresponding policy's normal retrieval score. With visually similar distractors, the mean drop falls from 30.7 to 10.4 percentage points. Table~\ref{tab:app_distraction_tasks} reports variation across runs.}
\label{fig:experience_distraction}
\end{figure}

Visually similar events can suggest the wrong destination in PBB or repeat a completed press in PB.
Under these distractors, the task-aware \method{} control achieves 85.6\% mean success, compared with 61.8\% without explicit effect comparison (Figure~\ref{fig:experience_distraction}).
This 23.8-point gap includes a 3.5-point advantage under normal retrieval. After accounting for that baseline, effect comparison reduces the drop by 20.0 points on PBB and 20.6 on PB (Table~\ref{tab:app_distraction_tasks}).

\begin{table}[H]
\centering\small
\caption{\textbf{Task-level experience-distraction results (\%).} Mean $\pm$ sample SD across five evaluation runs, with 100 rollouts per task/run. The recollection-only row is the normal-condition reference. Bold/underlined means are best/second-best within each retrieval condition.}
\label{tab:app_distraction_tasks}
\begin{tabular}{llcc}
\toprule
\theadrow
\thdr{Method} & \thdr{Retrieved events} & \thdr{Put Back Block $\uparrow$} & \thdr{Press Button $\uparrow$} \\
\midrule
\method{} & Normal & $\mathbf{100.0}\pm0.0$ & $\mathbf{92.0}\pm1.6$ \\
 & Random distractors & $\mathbf{94.4}\pm3.4$ & $\mathbf{86.2}\pm4.8$ \\
 & Similar distractors & $\mathbf{89.6}\pm3.5$ & $\mathbf{81.6}\pm4.4$ \\
\midrule
Without explicit comparison & Normal & $\underline{95.8}\pm2.2$ & $\underline{89.2}\pm2.5$ \\
 & Random distractors & $\underline{83.4}\pm4.5$ & $\underline{75.6}\pm4.7$ \\
 & Similar distractors & $\underline{65.4}\pm5.0$ & $\underline{58.2}\pm6.6$ \\
\midrule
Recollection only & Reference & $73.4\pm4.0$ & $64.4\pm5.7$ \\
\bottomrule
\end{tabular}
\end{table}

Under similar distraction, \method{} exceeds the recollection-only reference by 16.2 points on PBB and 17.2 on PB, while the variant without effect comparison falls 8.0 and 6.2 points below it.
Checking effects thus preserves the benefit of retrieval on both tasks when appearance alone can favor a misleading motion.
We next test this decision directly by executing the candidates from a common state.

\subsection{Candidate Assessment and Selective Admission}
\label{app:mechanism_probes}

We first test whether a predicted effect helps identify an applicable action, then ask how strongly that action should guide generation.
For a fixed query $t$, we write $\widehat E_i$ and $\ell_i^{\rm rank}$ for $\widehat E_{t,i}$ and $\ell^{\rm rank}_{t,i}$.

\subsubsection{Effect Accuracy and Task-Appropriate Selection}
\label{app:effect_probes}

\begin{table}[!ht]
\centering\small
\caption{\textbf{Candidate-effect assessment on 720 queries.} All three references use the same states, proposals and outcome labels. Tied pairs receive half credit for ordering. For applicable choice, we average the applicability labels of all proposals tied for the highest score.}
\label{tab:effect_probes}
\begin{tabularx}{\linewidth}{Xcccc}
\toprule
\theadrow
\thdr{Effect reference} & \thdr{MSE $\downarrow$} & \thdr{Ordering $\uparrow$} & \thdr{Tie rate} & \thdr{Applicable choice $\uparrow$} \\
\midrule
Historical $E_i$ & 0.055 & 0.414 & 0.03\% & 17.6\% \\
Query-only $r_t$ & 0.043 & 0.500 & 100\% & 16.3\% \\
Predicted $\widehat E_i$ & \textbf{0.032} & \textbf{0.642} & \textbf{0.00\%} & \textbf{19.7\%} \\
\bottomrule
\end{tabularx}
\end{table}

\paragraph{Shared execution and independent outcomes.}
We fix the checkpoint, source episodes, stages and queries before scoring. We evaluate 240 queries from 24 episodes for each of Put Back Block (PBB), Press Button (PB) and Battery Try (BT), with 32 proposals per query.
For each adapted proposal $\mu_i$, we restore the simulator, controller, task progress, random state and observation history.
We execute $H=32$ commands without replanning and apply the checkpoint's pooling map $\mathcal P_{\mathrm{eff}}$ to the starting features and their change to obtain
\begin{equation}
 E^{\mathrm{obs}}_{t,i}=\mathcal P_{\mathrm{eff}}\!\left(
 \Phi(o_t),\Phi(o^{\mu_i}_{t+H})-\Phi(o_t)\right).
 \label{eq:effect_probe_target}
\end{equation}
The 22,578 branches that reach the full horizon enter the effect evaluation. We assess choice over all 23,040 branches, including early terminations with known outcomes. A predefined next-interaction criterion or blinded outcome review determines each applicability label $a_{t,i}$ independently of the scores.

\paragraph{Effect accuracy.}
We compare $F_{t,i}\in\{E_i,r_t,\widehat E_i\}$ with $E^{\mathrm{obs}}_{t,i}$ on shared valid endpoints using the feature-width-normalized MSE $d_E$ defined in Appendix~\ref{app:learning_details}.
The three references distinguish a stored historical effect, a candidate-independent requirement, and an action-conditioned prediction in the current world context.
We average candidates within query, then queries within source episode, episodes within task, and tasks with equal weights.

\paragraph{Ordering and applicable choice.}
Let $s^F_{t,i}=\kappa(F_{t,i},r_t)$ and $s^{\mathrm{obs}}_{t,i}=\kappa(E^{\mathrm{obs}}_{t,i},r_t)$.
We retain 325,833 pairs of complete branches across all queries, using $\mathcal P_t=\{(i,j):i<j,\ |s^{\mathrm{obs}}_{t,i}-s^{\mathrm{obs}}_{t,j}|>\delta_{\mathrm{obs}}\}$ within each query.
With $\operatorname{sgn}_\delta(x)=0$ for $|x|\leq\delta$ and $\operatorname{sign}(x)$ otherwise, ordering agreement is
\begin{equation}
 h^F_{t,ij}=\begin{cases}
 1/2,&\operatorname{sgn}_{\delta_{\mathrm{pred}}}(s^F_{t,i}-s^F_{t,j})=0,\\
 1,&\operatorname{sgn}_{\delta_{\mathrm{pred}}}(s^F_{t,i}-s^F_{t,j})
       =\operatorname{sign}(s^{\mathrm{obs}}_{t,i}-s^{\mathrm{obs}}_{t,j}),\\
 0,&\text{otherwise}.
 \end{cases}
 \label{eq:tie_ordering}
\end{equation}
We average over pairs within a query, then over queries, episodes and tasks as above. The tie rate is the fraction of comparable pairs with tied predicted scores.
Queries without comparable pairs are excluded from ordering agreement.
Development repeatability checks determine all tolerances before held-out evaluation.

For the maximum-score tie set $\mathcal T_t^F$, applicable choice is
$|\mathcal T_t^F|^{-1}\sum_{i\in\mathcal T_t^F}a_{t,i}$ when all its labels are known, matching uniform tie breaking.
The query-only score assigns the same value to all 32 proposals. Its ordering agreement is therefore 0.500, and its choice accuracy equals the fraction of applicable candidates, $3{,}755/23{,}040=16.3\%$.

Predicting effects in the current scene improves ordering agreement from 0.414 to 0.642 (Table~\ref{tab:effect_probes}).
With the candidate pools fixed, predicted effects yield 142 applicable choices in 720 queries (19.7\%) compared with 127 (17.6\%) for historical effects, a gain of 2.1 percentage points.
The selector gains two hits on PBB, four on PB and nine on BT, where an earlier insertion attempt can rule out a visually plausible action.

\begingroup
\raggedbottom

\subsubsection{Candidate-Specific Effects and Full-Selector Quality}
\label{app:rebuttal_selector}

Does predicted compatibility still improve selection when the policy already scores candidates by rank and continuity?
We test this on a separate cohort of 600 queries, 200 per task (Tables~\ref{tab:rebuttal_coverage}--\ref{tab:rebuttal_effect_deltas}).

\paragraph{Shared queries, branches, and outcome labels.}
For each task we fix ten queries in each of 20 held-out episodes. Simulator predicates identify five replans during approach or alignment and five during contact or completion before scoring.
We cache the requirement, $K=32$ adapted proposals, rank scores and cursor state once per query.
Following Appendix~\ref{app:effect_probes}, we restore the same simulator, controller, task progress, random state and history for each proposal and execute its 32 commands before refinement.

Only the evaluator uses simulator predicates. On PBB the action must advance the correct grasp or return to the original pad without a wrong placement. On PB it must advance the approach to the required button or register a permitted press within the remaining count. On BT it must advance battery alignment or insertion without repeating an attempt ruled out by feedback.
We assign a stage-specific predicate before evaluation and freeze the geometric tolerances on development episodes.
Reaching the specified contact region, grasp or interaction without an invalid transition gives $a_{t,i}=1$. Failure gives zero, and unresolved outcomes remain unknown.

\begin{table}[H]
\centering\small
\caption{\textbf{Branch-cohort accounting.}
Full endpoints, early task termination, and missing endpoints partition attempted branches.
Applicability counts are separate: an early terminal outcome can still have a known label.
Coverage and choice accuracy use the same fully labelled query cohort.}
\label{tab:rebuttal_coverage}
\begin{tabular}{lrrr}
\toprule
\theadrow
\thdr{Accounting item} & \thdr{PBB} & \thdr{PB} & \thdr{BT} \\
\midrule
Source episodes / queries & 20 / 200 & 20 / 200 & 20 / 200 \\
Attempted candidate branches & 6,400 & 6,400 & 6,400 \\
Complete $H$-step endpoints & 6,338 & 6,258 & 6,185 \\
Early task termination & 62 & 142 & 215 \\
Missing endpoints / unknown labels & 0 / 0 & 0 / 0 & 0 / 0 \\
Applicable / inapplicable labels & 1,134 / 5,266 & 1,003 / 5,397 & 851 / 5,549 \\
Common fully labelled queries & 200 & 200 & 200 \\
Queries with at least two full endpoints & 200 & 200 & 200 \\
Queries with comparable effect pairs & 197 & 192 & 186 \\
Queries with an applicable candidate & 121 & 88 & 79 \\
Applicable-pool coverage (\%) & 60.5 & 44.0 & 39.5 \\
\bottomrule
\end{tabular}
\end{table}

\paragraph{Candidate-specific effect error.}
For the shared complete-endpoint candidate set $\mathcal V_t$ at query $t$, center each reference $F_{t,i}\in\{E_i,r_t,\widehat E_i\}$ and its observed target within that same set:
\begin{equation}
 \widetilde F_{t,i}=F_{t,i}-\frac{1}{|\mathcal V_t|}\sum_{j\in\mathcal V_t}F_{t,j},\quad
 \widetilde E^{\mathrm{obs}}_{t,i}=E^{\mathrm{obs}}_{t,i}
 -\frac{1}{|\mathcal V_t|}\sum_{j\in\mathcal V_t}E^{\mathrm{obs}}_{t,j}.
 \label{eq:rebuttal_centering}
\end{equation}
The centered error is $|\mathcal V_t|^{-1}\sum_{i\in\mathcal V_t}d_E(\widetilde F_{t,i},\widetilde E^{\mathrm{obs}}_{t,i})$, with $d_E$ defined in Appendix~\ref{app:learning_details}; queries with fewer than two complete endpoints are excluded from this metric and counted separately.
Subtracting each query's mean isolates variation across candidate outcomes; the centered query-only prediction is zero by construction.
Ordinary MSE and ordering agreement retain the definitions in Appendix~\ref{app:effect_probes}.
Development-branch repeatability checks fix ordering tolerances before held-out evaluation.

\begin{table}[H]
\centering\small
\caption{\textbf{Effect prediction within shared queries.}
Centering removes each query's mean effect. Macro values average the reported task scores with equal weight. The query-only score ties every pair, giving 0.500 ordering agreement by construction.}
\label{tab:rebuttal_effects}
\begin{tabular}{llccc}
\toprule
\theadrow
\thdr{Task} & \thdr{Effect reference} & \thdr{MSE $\downarrow$} & \thdr{Centered MSE $\downarrow$} & \thdr{Ordering $\uparrow$} \\
\midrule
PBB & Historical $E_i$ & 0.050 & 0.038 & 0.432 \\
 & Query-only $r_t$ & 0.039 & 0.033 & 0.500 \\
 & Predicted $\widehat E_i$ & 0.028 & 0.021 & 0.675 \\
PB & Historical $E_i$ & 0.058 & 0.040 & 0.413 \\
 & Query-only $r_t$ & 0.043 & 0.038 & 0.500 \\
 & Predicted $\widehat E_i$ & 0.033 & 0.024 & 0.647 \\
BT & Historical $E_i$ & 0.063 & 0.044 & 0.381 \\
 & Query-only $r_t$ & 0.048 & 0.041 & 0.500 \\
 & Predicted $\widehat E_i$ & 0.037 & 0.029 & 0.609 \\
\midrule
Macro & Historical $E_i$ & 0.057 & 0.041 & 0.409 \\
 & Query-only $r_t$ & 0.043 & 0.037 & 0.500 \\
 & Predicted $\widehat E_i$ & 0.033 & 0.025 & 0.644 \\
\bottomrule
\end{tabular}
\end{table}

\paragraph{Separate retrieval coverage from selection quality.}
All 600 queries in $\mathcal Q$ have complete applicability labels, including those with early terminations (Table~\ref{tab:rebuttal_coverage}). We retain every candidate regardless of its score or endpoint availability.
Let $p^s_{t,i}$ be the selection probability for rule $s$, uniform over its maximum-score ties (absolute score tolerance $10^{-8}$), and let $\mathcal Q^+=\{t\in\mathcal Q:\max_i a_{t,i}=1\}$.
Define per-query choice accuracy $c_t^s=\sum_i p^s_{t,i}a_{t,i}$, pool coverage $\Pr(t\in\mathcal Q^+)$, all-query accuracy $\mathbb E[c_t^s]$, and covered-pool accuracy $\mathbb E[c_t^s\mid t\in\mathcal Q^+]$.
We weight queries equally within each episode and episodes equally within each task. For conditional accuracy we renormalize these weights over $\mathcal Q^+$ within each task.
All-query accuracy for a task is the product of its coverage and conditional accuracy.

We compare uniform sampling, historical compatibility $\kappa(E_i,r_t)$, predicted compatibility $\kappa(\widehat E_i,r_t)$, rank plus continuity $\ell_i^{\mathrm{rank}}+b_{t,i}$ and the full selector in Eq.~\eqref{eq:selection}.
All rules use the same checkpoint, proposals, requirement and cached cursor state. This isolates the scoring rule, whereas Table~\ref{tab:ablation} evaluates the separately trained policy without explicit comparison.

\begin{table}[H]
\centering\small
\setlength{\tabcolsep}{8pt}
\caption{\textbf{Independent applicability of selected actions (\%).}
Each cell gives accuracy over all queries / queries with at least one applicable candidate. Each task has 200 queries, of which 121, 88 and 79 are covered for PBB, PB and BT, respectively (Table~\ref{tab:rebuttal_coverage}). Macro averages the three task rates before rounding.}
\label{tab:rebuttal_selection}
\begin{tabular}{lcccc}
\toprule
\theadrow
\thdr{Selection rule} & \thdr{PBB} & \thdr{PB} & \thdr{BT} & \thdr{Macro} \\
\midrule
Uniform random & 17.72 / 29.29 & 15.67 / 35.62 & 13.30 / 33.66 & 15.56 / 32.86 \\
Historical compatibility & 19.50 / 32.23 & 17.50 / 39.77 & 15.00 / 37.97 & 17.33 / 36.66 \\
Predicted compatibility & 23.00 / 38.02 & 20.50 / 46.59 & 16.50 / 41.77 & 20.00 / 42.13 \\
$\ell^{\mathrm{rank}}+b$ & 26.50 / 43.80 & 23.00 / 52.27 & 20.00 / 50.63 & 23.17 / 48.90 \\
Full selector & 32.00 / 52.89 & 28.50 / 64.77 & 23.50 / 59.49 & \textbf{28.00 / 59.05} \\
\bottomrule
\end{tabular}
\end{table}

\begin{table}[H]
\centering\small
\caption{\textbf{Within-query comparisons on fixed candidate pools.}
We compute each difference by task, then average across tasks. Centered MSE uses the task values in Table~\ref{tab:rebuttal_effects}. Choice uses all 200 queries per task in Table~\ref{tab:rebuttal_selection}.}
\label{tab:rebuttal_effect_deltas}
\begin{tabularx}{\linewidth}{Xrrrr}
\toprule
\theadrow
\thdr{Contrast} & \thdr{PBB} & \thdr{PB} & \thdr{BT} & \thdr{Macro} \\
\midrule
Centered MSE, predicted minus query-only & $-0.012$ & $-0.014$ & $-0.012$ & $-0.013$ \\
Centered MSE, predicted minus historical & $-0.017$ & $-0.016$ & $-0.015$ & $-0.016$ \\
Choice, predicted minus historical (pp) & $+3.50$ & $+3.00$ & $+1.50$ & $+2.67$ \\
Choice, full selector minus $\ell^{\mathrm{rank}}+b$ (pp) & $+5.50$ & $+5.50$ & $+3.50$ & $+4.83$ \\
\bottomrule
\end{tabularx}
\end{table}

\paragraph{Candidate discrimination and decision quality.}
Predicting effects in the current scene lowers centered MSE from 0.041 to 0.025 and raises ordering agreement from 0.409 to 0.644 relative to historical effects (Table~\ref{tab:rebuttal_effects}).
Centering removes the change common to all proposals at a state, so the lower error reflects how well the predictor distinguishes the available actions.
This distinction changes which action the policy selects. With compatibility as the sole criterion, predicted effects yield 120 applicable choices in 600 queries, compared with 104 for historical effects, a gain of 2.67 percentage points (Table~\ref{tab:rebuttal_effect_deltas}).

Adding the effect comparison to rank and continuity raises applicable choices from 139 to 168 of 600, a gain of 4.83 points.
Only 288 pools contain an applicable action (Table~\ref{tab:rebuttal_coverage}). Within these pools, accuracy averaged equally across tasks rises from 48.90\% to 59.05\% (Table~\ref{tab:rebuttal_selection}).
Because the candidate pools are fixed, this 10.15-point gain isolates the selector's ability to recognize useful actions before generation.

\subsubsection{Adaptive Utility Beyond Deterministic Admission Rules}
\label{app:rebuttal_gate}

Even the best-ranked action can have the wrong effect. We first test whether the gate gives more weight to applicable proposals after the deterministic checks, then measure how this choice affects task completion.

\paragraph{Proposal quality before refinement.}
We use PBB and PB queries distinct from those in Appendix~\ref{app:rebuttal_selector}. For each retrieval condition, we sample ten replans from each of 20 held-out episodes per task (200 queries per task).
Before refinement, we log the selected action, raw utility $\alpha_t$, effective gate $g_t$ and eligibility checks.
We evaluate the candidate pool at each restored state using the task predicates above. Every pool is nonempty and every selected action has a known label.

We count a pool as covered when at least one proposal is applicable. Under normal retrieval, random replacement and visually similar replacement (Appendix~\ref{app:distraction_protocol}), 213, 214 and 193 of 400 pools are covered (53.25\%, 53.50\% and 48.25\%).
The selector chooses an applicable action on 119, 106 and 90 of 400 queries, respectively. Pooling the two tasks gives 55.87\% ($119/213$), 49.53\% ($106/214$) and 46.63\% ($90/193$) accuracy on covered queries.
Random replacement leaves coverage almost unchanged while reducing the number of hits by 13. This motivates assessing the selected action itself before using it to guide generation.

We set $v_t^{\mathrm{det}}=1$ when the selected proposal passes the availability, provenance, continuity and hard repetition checks. Among these eligible proposals, we compare the unrounded $\alpha_t$ with $\alpha_{\min}=0.15$.
The effective gate includes all vetoes and discounts repeated actions, so a proposal that passes the threshold can still receive a positive weight below 0.15 (Appendix~\ref{app:gate_details}).

\begin{table}[H]
\centering\small
\setlength{\tabcolsep}{6pt}
\caption{\textbf{Gate response to selected proposals.} $N/N_{\mathrm{det}}$ gives the total and eligible counts. We report medians [Q1, Q3] to two decimals for $\alpha_t$ among eligible proposals and for $g_t$ among all selections, including vetoes. The rejection rate is the fraction of eligible proposals with unrounded $\alpha_t<0.15$.}
\label{tab:rebuttal_gate_quality}
\begin{tabular}{llrccc}
\toprule
\theadrow
\thdr{Retrieval} & \thdr{Applicability} & \thdr{$N/N_{\mathrm{det}}$} & \thdr{$\alpha_t\mid v^{\mathrm{det}}=1$} & \thdr{$g_t$} & \thdr{Rejected (\%)} \\
\midrule
Normal & Applicable & 119 / 110 & .70 [.50, .84] & .54 [.26, .72] & 5.5 \\
 & Inapplicable & 281 / 231 & .22 [.10, .34] & .03 [.00, .15] & 36.4 \\
Random & Applicable & 106 / 100 & .65 [.45, .82] & .46 [.27, .64] & 5.0 \\
 & Inapplicable & 294 / 227 & .19 [.09, .34] & .00 [.00, .14] & 45.8 \\
Similar & Applicable & 90 / 84 & .67 [.54, .80] & .52 [.33, .64] & 8.3 \\
 & Inapplicable & 310 / 220 & .15 [.05, .39] & .00 [.00, .09] & 50.5 \\
\bottomrule
\end{tabular}
\end{table}

\begin{table}[H]
\centering\small
\setlength{\tabcolsep}{7pt}
\caption{\textbf{Reasons for rejection and final gate activity (\%).} Each row uses all 400 queries. We attribute each rejection to the first failed check from left to right. Continuous attenuation alone leaves the gate active.}
\label{tab:rebuttal_veto}
\begin{tabular}{lccccc}
\toprule
\theadrow
\thdr{Retrieval} & \thdr{Other eligibility} & \thdr{Continuity} & \thdr{Repetition} & \thdr{$\alpha_t<\alpha_{\min}$} & \thdr{Active $g_t>0$} \\
\midrule
Normal & 1.25 & 8.00 & 5.50 & 22.50 & 62.75 \\
Random & 4.00 & 7.25 & 7.00 & 27.25 & 54.50 \\
Similar & 3.50 & 10.50 & 10.00 & 29.50 & 46.50 \\
\bottomrule
\end{tabular}
\end{table}

The gate is active on 62.75\% of queries under normal retrieval and 46.50\% with similar distractors (Table~\ref{tab:rebuttal_veto}).
In the latter condition, 304 of 400 proposals pass the deterministic checks. The learned threshold rejects another 118, leaving 186 active.
To measure the contribution of adapting utility to each proposal, we keep the deterministic checks fixed and vary the score supplied to the generator.

\paragraph{A matched constant-utility control.}
The control uses $\alpha_0=0.50$ in both the flow initialization and candidate conditioning during training and deployment.
We selected this value from $\{0.25,0.50,0.75\}$ in development runs with a common budget, weighting tasks and retrieval conditions equally and breaking ties in favor of the smaller value.
Both variants train the utility head with the same auxiliary loss. The constant control substitutes $\alpha_0$ for its output before thresholding and repetition discounting, so both policies retain the same eligibility and withdrawal rules.
We match the retrieval and ranking procedures, initialization, data order, optimizer schedule, action horizon, execution prefix, flow evaluations, corruption schedules and checkpoint selection.

For each paired training seed (11, 22 and 33), we evaluate both policies on 100 paired resets per task and condition, matching the donor and policy noise schedules at reset.
The policies then follow their own trajectories. Across two tasks and three conditions this gives 3,600 evaluation episodes.
Table~\ref{tab:rebuttal_constant_gate} measures variation across training seeds. The five evaluation runs in Figure~\ref{fig:experience_distraction} instead vary resets and sampling for the effect-comparison ablation.

\begin{table}[H]
\centering\small
\setlength{\tabcolsep}{8pt}
\caption{\textbf{Learned versus constant utility (\%).}
We report the mean $\pm$ sample SD across three training seeds. Macro scores average both tasks within each seed.
Drop is the within-seed decrease from normal to similar retrieval, in percentage points. We compute all differences before rounding.}
\label{tab:rebuttal_constant_gate}
\begin{tabular}{llcccc}
\toprule
\theadrow
\thdr{Task} & \thdr{Utility} & \thdr{Normal $\uparrow$} & \thdr{Random $\uparrow$} & \thdr{Similar $\uparrow$} & \thdr{Similar drop $\downarrow$} \\
\midrule
PBB & Learned & $\boldsymbol{99.3\pm0.6}$ & $\boldsymbol{94.3\pm2.1}$ & $\boldsymbol{89.0\pm2.6}$ & $\boldsymbol{10.3\pm2.5}$ \\
 & Constant & $99.0\pm1.0$ & $89.7\pm2.3$ & $78.3\pm3.1$ & $20.7\pm2.1$ \\
PB & Learned & $\boldsymbol{92.3\pm2.1}$ & $\boldsymbol{86.3\pm2.5}$ & $\boldsymbol{81.7\pm2.1}$ & $\boldsymbol{10.7\pm2.1}$ \\
 & Constant & $91.3\pm2.5$ & $81.7\pm3.1$ & $69.7\pm2.9$ & $21.7\pm1.2$ \\
\midrule
Macro & Learned & $\boldsymbol{95.8\pm1.2}$ & $\boldsymbol{90.3\pm2.1}$ & $\boldsymbol{85.3\pm2.0}$ & $\boldsymbol{10.5\pm1.3}$ \\
 & Constant & $95.2\pm1.8$ & $85.7\pm2.1$ & $74.0\pm2.8$ & $21.2\pm1.0$ \\
\bottomrule
\end{tabular}
\end{table}

\begin{figure}[H]
\centering
\includegraphics[width=0.48148\linewidth]{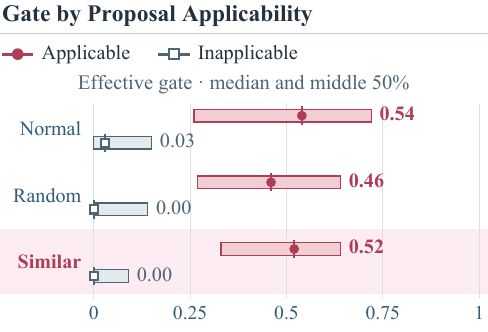}\hfill
\includegraphics[width=0.48148\linewidth]{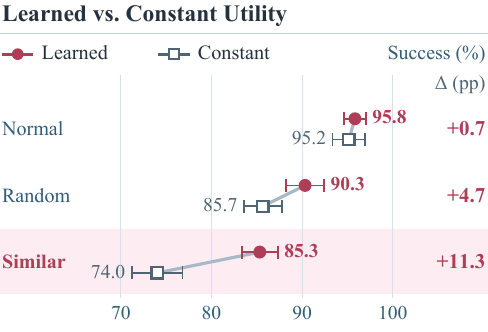}
\caption{\textbf{Adaptive reliance on retrieved actions.} Left, markers and bars show the median and interquartile range of the effective gate for applicable and inapplicable proposals (400 queries per condition, Table~\ref{tab:rebuttal_gate_quality}). Right, mean success and sample SD across three training seeds (Table~\ref{tab:rebuttal_constant_gate}). Differences use unrounded means.}
\label{fig:gate_behavior}
\end{figure}

\paragraph{Adaptive strength and structural withdrawal.}
The advantage of learned over constant utility grows from 0.7 percentage points under normal retrieval to 4.7 with random distractors and 11.3 with visually similar distractors (Figure~\ref{fig:gate_behavior}).
In the last condition, the learned policy succeeds in 512 of 600 trials, compared with 444 for the constant control.
Relative to normal retrieval, learned utility reduces the drop in success by 10.7 points, from 21.2 to 10.5 (Table~\ref{tab:rebuttal_constant_gate}).
Adapting how much each proposal guides generation therefore cuts the loss by half when visual similarity is misleading.

The separate fixed-query study helps explain this result. Under similar distraction, the median effective gate is 0.52 for applicable proposals and 0.00 for inapplicable ones (Table~\ref{tab:rebuttal_gate_quality}).
Among proposals that pass the deterministic checks, the learned threshold rejects 111 of 220 inapplicable actions (50.5\%) and 7 of 84 applicable ones (8.3\%).
The gate therefore preserves guidance from 77 of 84 useful proposals while excluding half of the unsuitable ones from both initialization and conditioning.

\endgroup

\subsubsection{Shared Withdrawal Under Candidate Replacement}
\label{app:gate_probes}

Figure~\ref{fig:read_mask} shows where the selected event enters the second attention read. We test whether closing the gate in Eq.~\eqref{eq:source} removes its influence on the action using 50 fixed development prefixes from five Press Button and five Put Back Block episodes.
With current inputs, sampling randomness, and conditioning masks fixed, we replace retrieved candidates while forcing both the source and candidate-conditioning gates to zero.
The resulting $32\times14$ action outputs are identical in all 50 comparisons.
This check verifies exact joint withdrawal of both candidate pathways under matched inputs.
\subsection{Real-World Tasks and Evaluation Protocol}
\label{app:realworld}

Banana-to-Box (B2B) and Duck-to-Box (D2B) probe repertoire reuse under changed layouts and poses (Section~\ref{sec:realworld}).
Return-to-Plate (R2P) and Same-Order-Retrieval (SOR) add episode-specific destination and order requirements for the same banana and rubber-duck objects, testing how recollection guides familiar interactions across task goals and scenes.
We evaluate 20 autonomous trials per method/task with shared resets and a fixed repertoire; recollection resets between trials.

\subsubsection{Platform, Data, and Shared Interface}
\label{app:realworld_hardware}

We use a single-arm AgileX PiPER-series manipulator with a parallel-jaw gripper.
Fast-WAM provides a same-family world--action reference, and $\pi_{0.5}$ provides a VLA reference under a shared physical action interface.
The comparison shares external (head) and wrist RGB views, proprioception, task instructions, training splits, reset schedules, and execution limits across methods.
Table~\ref{tab:realworld_hardware} records the data and adaptation configuration.

\begin{figure}[!t]
\centering
\includegraphics[width=\linewidth]{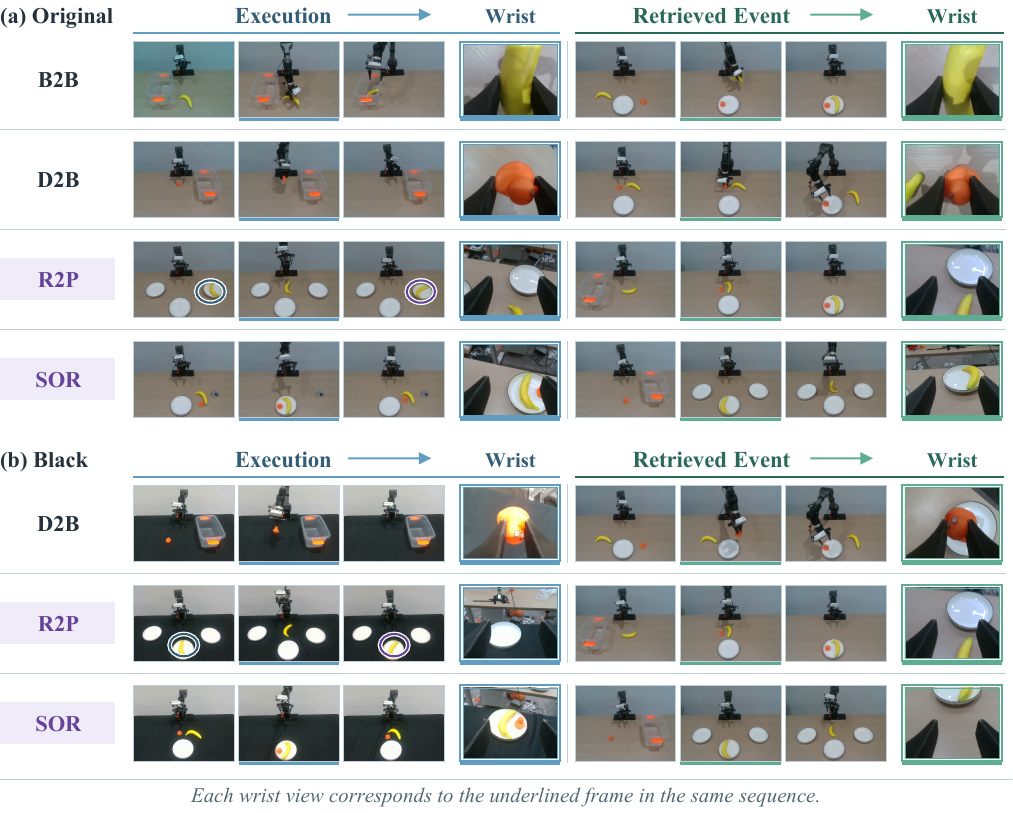}
\caption{\textbf{Physical executions and retrieved events across seven conditions.} Each row pairs an execution on the left with retrieved observations from another task on the right. The two sides have independent timelines. (a) Four tasks on the original tabletop. (b) Three tasks on a black tabletop.}
\label{fig:realworld_c4_sequences}
\end{figure}

\paragraph{Recorded demonstrations and preprocessing.}
The current real-robot dataset contains 25 teleoperated demonstrations,
partitioned into 20 training and 5 development episodes.
The train/development counts are 4/1 for Banana-to-Box,
4/1 for Duck-to-Box, 8/2 for Return-to-Plate, and
4/1 for Same-Order-Retrieval.
The processed catalog contains 12,333 command-bearing frames:
9,976 in training and 2,357 in development.
The episode-level training/development split is distinct from the tabletop-variation evaluation in Figure~\ref{fig:realworld_c4_sequences}.
The repertoire contains 1,356 events from the 20 training episodes only.
Retrieval uses $K=32$ and a $768+4$-dimensional visual--task key.
We account for demonstrations and autonomous policy trials separately.

\begin{table}[H]
\centering\small
\caption{\textbf{Physical-data and adaptation configuration.}
Data timing describes the demonstration stream; deployment actions use the interface specified below.}
\label{tab:realworld_hardware}
\begin{tabularx}{\linewidth}{p{0.25\linewidth}X}
\toprule
\theadrow
\thdr{Component} & \thdr{Recorded setting} \\
\midrule
Platform & PiPER-series single arm with parallel-jaw gripper. \\
Observation & External/head and wrist RGB; declared $640\times480$ inputs, resized to $224\times224$ per view and joined into a $224\times448$ image. \\
Proprioception & Seven dimensions: TCP position, rotation vector, and gripper width. \\
Action target & Six absolute joint targets in radians and absolute gripper width in meters. \\
Temporal interface & Nominal data rate 20\,Hz; prediction horizon $H=32$. \\
Training / repertoire & 20 train / five development demonstrations; 1,356 training-only events; $K=32$. \\
Adaptation configuration & BF16; per-device batch one, accumulation one; learning rate $10^{-4}$ with cosine decay; weight decay 0.01; gradient clipping 1.0. \\
Randomness / budget & Training seed 42; corruption seed 3407; eight epochs configured. \\
\bottomrule
\end{tabularx}
\end{table}

\paragraph{Consistent state and action semantics.}
The joint-action conversion retains TCP-based proprioception and republishes joint targets as actions.
Training normalization statistics and the event bank are rebuilt for this action representation.
Although both vectors have seven dimensions, state and action retain their respective Cartesian and joint-control semantics.
For absolute-joint alignment, the control-space starts $c_t,c_i^0$ refer to joint coordinates; TCP proprioception $q_t$ remains a distinct input to the learned adapters.
The 20\,Hz value describes demonstration sampling; the joint targets are absolute commands rather than frame-to-frame differences.

The adaptation entries specify the training settings; the nominal data frequency and epoch budget retain their configuration-level meaning.

\paragraph{Shared repertoire and traceable reuse.}
We build one repertoire from the 20 training episodes across all four tasks.
Inspection of its event indices confirms 1,356 training events and excludes the five development episodes.
Normalization uses the training partition.
This physical study uses the task-aware retrieval configuration of Appendix~\ref{app:protocols}. We retain the source episode and event identifiers to trace the retrieved actions.

Each indexed event contains its source task, episode, action interval, and observation history.
The retrieved cross-task observations in Figure~\ref{fig:realworld_c4_sequences} make repertoire reuse visible, while the physical tasks distinguish the episode-specific requirement supplied by recollection from the familiar behavior supplied by the repertoire.

\subsubsection{Four Tasks and Success Criteria}
\label{app:realworld_tasks}

\paragraph{B2B and D2B: action reuse across layouts.}
The robot grasps a banana or duck from the table and places it inside the box.
Evaluation configurations vary object and box positions and the object's initial pose within the declared workspace.
Methods share 20 reset configurations in randomized order.
Success requires the correct object to be released fully inside the box within the episode limit, with a stable final placement and no corrective assistance.
These tasks test whether familiar repertoire actions remain useful as grasp and placement geometry changes; the simulation component comparisons quantify the contribution of access to the repertoire.

\paragraph{R2P: retain the original destination.}
A banana initially occupies one of three visually identical plates; the robot moves it to a common table-center staging position and then returns it to its original plate.
The instruction refers to the original plate without naming its location.
The 20-reset schedule allocates the three starting plates as evenly as possible (7, 7, and 6 trials), independently of layout and method, and randomizes trial order.
After staging, the three plates are empty and the banana occupies the same central region; successful completion requires both transfers in order and a stable release on the correct source plate.
Trials without a return attempt fail the full-task criterion.
Uniform random destination choice succeeds with probability $1/3$ before accounting for the two required transfers.

\paragraph{SOR: retain the order of completed interactions.}
The same banana and rubber duck used in B2B and D2B are placed one at a time into a common receiving area and then retrieved in the same order.
Placement follows trial-varying one-step cues; retrieval refers to the order actually completed.
The schedule uses each placement order in ten trials and assigns final object positions independently of order across the evaluation layouts.
We design the retrieval phase so that transient placement cues have left the current input and final object arrangement is independent of chronology.
Success requires both placements and both retrievals in the recorded order within the episode limit; the first order violation ends sequence success.
Logging requested and completed placements separately makes the reference order explicit when an earlier action fails.

\paragraph{Historical cues at the decision point.}
R2P's original plate and SOR's placement order are established before the corresponding return or retrieval decisions.
Staging removes the banana from its initial plate, and SOR's transient placement cues leave the current camera views before retrieval.
The robot replans from current observations while retaining each policy's native episode history; the task criteria above score the resulting destination and order decisions.

\subsubsection{Outcome Accounting and Reporting}
\label{app:realworld_results}

\begin{table}[!ht]
\centering\small
\caption{\textbf{Physical task structure and episode-specific decisions.}
Success counts retain the original 20 autonomous trials per method/task; ordered phases are part of the full-task criterion.
Task difficulty and the diversity of the training-only repertoire are distinct evaluation axes.}
\label{tab:realworld_dependency}
\begin{tabularx}{\linewidth}{l>{\raggedright\arraybackslash}X>{\raggedright\arraybackslash}Xc}
\toprule
\theadrow
\thdr{Task} & \thdr{Required manipulation sequence} & \thdr{Controlled variation or historical reference} & \thdr{WARM} \\
\midrule
B2B / D2B & Pick up the named object, transport it, and release it stably inside the box. & Object/box layout and initial pose vary; objects are familiar. & 17/20; 16/20 \\
R2P & Source plate $\rightarrow$ common staging area $\rightarrow$ original source plate. & Three identical source plates occur 7/7/6 times; the return instruction does not name the plate. & 15/20 \\
SOR & Place two objects, then retrieve both in the completed placement order. & Both orders occur ten times; final object positions are assigned independently of chronology. & 15/20 \\
\bottomrule
\end{tabularx}
\end{table}

\paragraph{Task difficulty and retrieval ambiguity.}
R2P and SOR combine ordered manipulation with decisions whose reference is established earlier in the current episode.
The repertoire supplies familiar interaction structure, while recollection carries the destination or order needed for the current task.
These requirements make the physical study a test of history-dependent behavioral reuse, beyond successful grasping alone.
The repertoire contains 1,356 events from 20 training demonstrations, with five separate development demonstrations; the 20 autonomous test trials per task are counted independently.
A larger or more ambiguous repertoire tests a complementary property: whether consequence assessment remains useful when more retrieved experiences compete or the required skill is absent.
The present physical results establish the stated task and scene variations within the compact repertoire, without treating its event count as independent demonstration diversity.

Figure~\ref{fig:realworld}c reports autonomous successes out of 20 for each method and task under shared reset schedules.
Success follows the task-specific criteria above; timeouts, wrong-object actions, dropped objects, order violations, and corrective interventions count as failures.
The common denominator makes the four task comparisons directly interpretable, while the R2P destination and SOR order criteria distinguish history-dependent choices from physical execution.

\paragraph{Deployment sequences and retrieved cross-task events.}
Figure~\ref{fig:realworld_c4_sequences} extends the two examples in Figure~\ref{fig:realworld}b to seven physical conditions: B2B, D2B, R2P, and SOR on the original tabletop, plus D2B, R2P, and SOR on a black tabletop.
These sequences provide qualitative views of the four tasks; Figure~\ref{fig:realworld}c reports the 20-trial totals at task level, without separate per-appearance rates.
Each row shows one deployment and its wrist view on the left, with observations from retrieved events in other tasks on the right.
The pairs connect cross-task interaction histories to the policy's physical execution under the current goal and scene.

\paragraph{Scene variation and repertoire reuse.}
On the original tabletop, B2B and D2B progress from object pickup to stable placement in the box.
The D2B sequence repeats that transfer on the black tabletop, where the background appearance and object--box arrangement change.
Across these examples, retrieved events pair banana and duck interactions with different destinations, making reusable grasp-and-transport structure visible across goals.
The deployments show \method{} carrying that familiar manipulation into the changed scenes while completing the current object-to-box goal.

\paragraph{Recollection in history-dependent tasks.}
In both R2P scenes, the banana leaves its initial plate, reaches the central staging area, and returns to the same plate.
In both SOR scenes, the robot completes the placements and retrieves the objects in their earlier placement order.
The object identities remain familiar across all four tasks, while the correct R2P destination and SOR retrieval order depend on the current episode's past.
These visible choices connect recollection's episode-specific requirements to the repertoire's familiar manipulation behavior in physical execution.

Together, the seven examples make the two roles of retrospection concrete: selected cross-task events supply reusable action structure, and recollection carries the destination or order established earlier in the current episode.
The 20-trial comparison strengthens this visual evidence: \method{} succeeds on 15/20 R2P and SOR trials, while each baseline reaches at most 9/20.

\subsection{Recorded-Observation Deployment Cost}
\label{app:recorded_cost}

We profile the shared Full control at update 8,000 and the released FastWAM checkpoint on one H100 80GB using their deployment implementations, BF16 and batch size one.
Both receive the same 100 recorded current observations from five Press Button development episodes (20 replanning prefixes each), with 20 additional warmup queries per implementation.
We fix action horizon 32, execution prefix 4, and 10 flow evaluations.
Future observations are discarded before inference; WARM's episode memory receives the recorded executed actions, and generated actions are never executed.
This profile measures deployed inference cost on fixed observations; the WARM measurements are also reported as Full in the matched comparison in Appendix~\ref{app:matched_cost}.

\begin{table}[htbp]
\centering\small
\caption{\textbf{Recorded-observation deployment cost.} CUDA-synchronized latency over the full replanning path after warmup. Memory is the maximum PyTorch allocated/reserved GPU memory over 100 queries, excluding CPU bank storage and system RAM.}
\label{tab:recorded_cost}
\begin{tabular}{lrrrr}
\toprule
\theadrow
\thdr{Implementation} & \thdr{Median (ms)} & \thdr{p95 (ms)} & \thdr{Allocated (GiB)} & \thdr{Reserved (GiB)} \\
\midrule
FastWAM release & 366.3 & 381.8 & 23.31 & 23.58 \\
WARM & 473.4 & 500.3 & 23.62 & 23.74 \\
\bottomrule
\end{tabular}
\end{table}

The WARM bank contains 89,680 events, with exact CPU cosine retrieval and $K=32$; gathered candidates are transferred to the model device.
Recent-event and action-summary capacities are 20 and 8, respectively, while their observed occupancies are 0--8 and 0--8.
These observed history occupancies define the profiling workload, for which the median WARM/FastWAM latency ratio is 1.292.

\paragraph{Nested retrieval intervals.}
We additionally reconcile the retained retrieval stopwatches with all 100 synchronized outer measurements, with identical recorded sample keys and the declared warmup excluded.
Table~\ref{tab:retrieval_phase_cost} reports these inclusive intervals.
The per-query outer time minus the complete retrieval interval defines the remaining replanning work; it includes observation processing, causal history, source construction, sampling, and telemetry, and does not isolate WARM's adaptation, consequence, or gate modules.
Only means are additive across this nested retrieval/remainder partition.

\begin{table}[htbp]
\centering\small
\caption{\textbf{Nested retrieval stopwatch accounting.} We use the same 100 recorded development prefixes and the same 8,000-update Full checkpoint as in Table~\ref{tab:recorded_cost}. Retrieval subintervals are included in complete retrieval, which is included in full replanning. These inclusive intervals describe the measured computation.}
\label{tab:retrieval_phase_cost}
\begin{tabular}{lrrr}
\toprule
\theadrow
\thdr{Stopwatch interval} & \thdr{Mean (ms)} & \thdr{Median (ms)} & \thdr{p95 (ms)} \\
\midrule
Full replanning & 470.82 & 473.40 & 500.30 \\
Complete retrieval & 34.92 & 34.47 & 39.26 \\
\quad Image preprocessing & 8.64 & 8.49 & 9.78 \\
\quad Frozen DINO encoding & 5.82 & 5.74 & 6.38 \\
\quad Exact CPU bank search & 18.97 & 18.41 & 22.24 \\
\quad Candidate gather & 0.13 & 0.12 & 0.14 \\
\quad Remaining retrieval work & 1.36 & 1.35 & 1.41 \\
All other replanning work & 435.90 & 438.58 & 465.18 \\
\bottomrule
\end{tabular}
\end{table}

\paragraph{Timing boundary and initialization.}
We synchronize CUDA immediately before and after the whole deployed replanning call, including image/state preprocessing, retrieval and memory operations where present, generation, and queue publication.
Disk decoding and simulator execution are excluded.
WARM's call includes built-in policy telemetry; external evidence writing for the FastWAM reference is outside its timed call.
The latency difference therefore compares the deployed implementations with their respective instrumentation. Appendix~\ref{app:matched_success_validation} relates success to the inference cost of the matched model pair defined below.

\subsection{Matched-Model Recorded-Observation Cost}
\label{app:matched_cost}

We train Full and Pooled independently for 8,000 updates from the same base checkpoint with the same data, optimizer and learning rate schedule.
Pooled learns four memory tokens from all $K$ retrieved action, visual/effect, timing and context records alongside the same eight causal-history gist tokens.
It removes explicit adaptation, consequence scoring and influence gating; the four associated retrieval/effect/adaptation/gate losses are zero, and other objectives remain.
The comparison evaluates the complete designs with their corresponding supervision under a common training budget.

Both receive the same 100 observations from five Press Button development episodes (20 prefixes each), with 20 additional warmups per method.
We use one H100 80GB, BF16, batch one, $H=32$, execution prefix four, NFE ten, $K=32$, and recent/summary capacities 20/8.
Future observations are discarded; only recorded executed actions update history, and generated commands are never executed. The bank has 89,680 events.
CUDA synchronization encloses the complete deployed replanning call, including preprocessing, retrieval, history, generation, telemetry and queue publication; disk decoding, model construction and simulation are excluded.

\begin{table}[htbp]
\centering\small
\caption{\textbf{Matched-model full-replanning cost.} The same fixed observation schedule and budget, with separate warmups and prespecified Full-then-Pooled execution. Allocated/reserved memory is the measured peak PyTorch GPU memory, excluding CPU bank storage and system RAM.}
\label{tab:matched_recorded_cost}
\begin{tabular}{lrrrr}
\toprule
\theadrow
\thdr{Method} & \thdr{Median (ms)} & \thdr{p95 (ms)} & \thdr{Allocated (GiB)} & \thdr{Reserved (GiB)} \\
\midrule
Full & 473.4 & 500.3 & 23.62 & 23.74 \\
Pooled & 476.5 & 501.1 & 23.61 & 23.75 \\
\bottomrule
\end{tabular}
\end{table}

Full and Pooled differ by 3.1\,ms in median latency, 0.8\,ms in p95 latency, and 0.01\,GiB in peak allocated memory. The same models achieve 69.0\% and 56.5\% mean success in Appendix~\ref{app:matched_success_validation}, connecting the behavioral gain to comparable measured inference cost. Table~\ref{tab:recorded_cost} retains the separate released-FastWAM deployment reference.

\paragraph{Instrumented component intervals.}
We separately observe the same Full model on these 100 prefixes after 20 warmups, using passive forward hooks and method observers.
Each of the five regions in Table~\ref{tab:matched_module_intervals} is invoked once in all 100 measured queries.
We record host wall and CUDA-stream event intervals; event resolution and evidence writing follow the outer query timings. Observers preserve method returns, parameters and the sampler.

\begin{table}[htbp]
\centering\small
\caption{\textbf{Observed Full component intervals (ms).} Medians and p95 over 100 queries. Event adaptation includes effect prediction and action-context construction; source resolution includes these regions, candidate ranking, the confidence gate and source construction. The confidence-gate row excludes subsequent eligibility/blending operations. Parent/child intervals overlap and include observer enqueue and host gaps, so each row describes its own measured region.}
\label{tab:matched_module_intervals}
\begin{tabularx}{\linewidth}{Xrrrr}
\toprule
\theadrow
\thdr{Region} & \thdr{Host median} & \thdr{Host p95} & \thdr{CUDA median} & \thdr{CUDA p95} \\
\midrule
Source resolution (inclusive) & 14.940 & 16.166 & 14.895 & 16.107 \\
Event adapter (inclusive) & 3.170 & 3.327 & 3.133 & 3.290 \\
Effect prediction & 0.600 & 0.644 & 0.565 & 0.610 \\
Candidate reranker & 0.548 & 0.579 & 0.530 & 0.561 \\
Confidence-gate forward & 0.723 & 0.771 & 0.692 & 0.739 \\
\bottomrule
\end{tabularx}
\end{table}

The instrumented outer median/p95 is 477.2/506.5\,ms. Table~\ref{tab:matched_recorded_cost} gives the uninstrumented comparison, while the component rows here localize the computation performed during consequence assessment and gating; the inclusive intervals are interpreted individually.

\begingroup
\subsection{Additional Controlled Evaluations}
\label{app:additional_validation}
The controls in Tables~\ref{tab:matched_success_validation}--\ref{tab:bank_validation} use a common budget of 8,000 updates. We evaluate the same Full and Pooled checkpoints that we timed in Table~\ref{tab:matched_recorded_cost}.
The candidate-loss ablation matches the initialization and data order of Full. The remaining interventions use frozen policies.
We resample paired observations within each task, grouping local outcomes by source episode and task successes by reset.

\Needspace{5\baselineskip}
\subsubsection{Matched Performance with Simple Experience Conditioning}
\label{app:matched_success_validation}
Pooled learns four memory tokens from retrieved action, visual/effect, timing, and context records alongside eight causal-history gist tokens.
Full additionally adapts proposals, assesses consequences, and regulates candidate influence, with each model using the corresponding objectives described in Appendix~\ref{app:matched_cost}.
We evaluate both policies on a new set of 100 paired resets per task.
For each task, we compute the paired bootstrap distribution of the success rate difference exactly. We enumerate all counts of Full wins, ties and Pooled wins in 100 draws with replacement, weighting each outcome by its empirical multinomial probability.
For the equal-task mean, we convolve the two independent task distributions and divide each possible sum by two.
The 2.5th and 97.5th percentiles give the interval for each estimate.

\begin{table}[H]
\centering\small
\setlength{\tabcolsep}{5pt}
\caption{\textbf{Matched Full/Pooled task success.} Differences are Full minus Pooled in percentage points.}
\label{tab:matched_success_validation}
\begin{tabular}{lcccc}
\toprule
\theadrow
\thdr{Task} & \thdr{Full} & \thdr{Pooled} & \thdr{Difference [95\% CI]} & \thdr{$p$}\\
\midrule
PB & 82/100 & 69/100 & $+13\ [6,21]$ & 0.00235\\
BT & 56/100 & 44/100 & $+12\ [5,20]$ & 0.00418\\
Equal-task mean & 69.0\% & 56.5\% & $+12.5\ [7.5,18.0]$ & ---\\
\bottomrule
\end{tabular}
\end{table}

Full alone succeeds on 15 PB and 14 BT resets, while Pooled alone succeeds on two resets in each task.
Both policies receive retrieved records and episode history. The gains on both tasks support adapting retrieved actions to the current state, predicting their effects and regulating how strongly they guide generation.
Together with the same models' cost profile in Table~\ref{tab:matched_recorded_cost}, the comparison links the 12.5-point mean gain to median and p95 latency differences below 1\%.

\Needspace{5\baselineskip}
\subsubsection{Contribution of the Shared-Query Candidate Regularizer}
\label{app:candidate_regularizer_validation}
We reuse the Press Button and Battery Try queries from Table~\ref{tab:rebuttal_selection} for the ablation in Table~\ref{tab:candidate_regularizer_validation} and the refinement study in Table~\ref{tab:refinement_validation}.
For each of the 200 queries per task, both studies use the same 32 adapted proposals, their execution outcomes and their applicability labels.
Table~\ref{tab:rebuttal_coverage} reports the branch counts and coverage for both tasks.

To isolate the contribution of $\mathcal L_{\mathrm{cand}}$, we keep the weight of the factual loss fixed.
On examples with valid candidates, Full uses $0.5\mathcal L_{\mathrm{fact}}+0.5\mathcal L_{\mathrm{cand}}$ and the ablation uses $0.5\mathcal L_{\mathrm{fact}}$. All other examples retain the original factual objective.
Both models rank the proposals by $\kappa_i$ against the same requirement with a fixed tie rule, so the Full model's choices correspond to the predicted compatibility row in Table~\ref{tab:rebuttal_selection}.

\begin{table}[H]
\centering\small
\setlength{\tabcolsep}{4pt}
\caption{\textbf{Candidate-regularizer removal.} Both models score the same proposals. Differences use Full minus the ablation.}
\label{tab:candidate_regularizer_validation}
\begin{tabularx}{\linewidth}{Xcc}
\toprule
\theadrow
\thdr{Measurement} & \thdr{PB} & \thdr{BT}\\
\midrule
Full centered MSE & 0.023746 & 0.029301\\
Without $\mathcal L_{\mathrm{cand}}$: centered MSE & 0.028558 & 0.032787\\
MSE difference & $-0.004812$ & $-0.003486$\\
Relative MSE reduction & 16.85\% & 10.63\%\\
Full effect-based applicable choice & 41/200 & 33/200\\
Without $\mathcal L_{\mathrm{cand}}$: applicable choice & 29/200 & 26/200\\
Choice gain (pp) & $+6.0$ & $+3.5$\\
\bottomrule
\end{tabularx}
\end{table}

The candidate loss lowers centered MSE by 16.85\% on PB and 10.63\% on BT (Table~\ref{tab:candidate_regularizer_validation}).
This improved discrimination between motions translates into better choices. With the scoring rule fixed, Full selects an applicable action on 12 more PB queries and seven more BT queries.

\Needspace{5\baselineskip}
\subsubsection{From Proposal Refinement to Final Task Success}
\label{app:refinement_validation}
We compare the full selector's proposal (Raw, Table~\ref{tab:rebuttal_selection}) with two outputs of the same decoder. Refined uses the proposal, while Candidate-null uses a Gaussian source and zero candidate conditioning.
All three 32-command chunks start from the same restored state and history and use the same progress criterion.

\begin{table}[H]
\centering\small
\caption{\textbf{Local action refinement.} Each task has 200 queries. The Refined--Null interval resamples source episodes.}
\label{tab:refinement_validation}
\begin{tabularx}{\linewidth}{Xcc}
\toprule
\theadrow
\thdr{Measurement} & \thdr{PB} & \thdr{BT}\\
\midrule
Raw applicable & 57/200 & 47/200\\
Refined applicable & 95/200 & 93/200\\
Candidate-null applicable & 82/200 & 83/200\\
Initially unsuitable proposals repaired & 42/143 (29.37\%) & 51/153 (33.33\%)\\
Net Refined--Raw gain (pp) & $+19.0$ & $+23.0$\\
Refined--Null gain (pp) [95\% CI] & $+6.5\ [2.5,11.0]$ & $+5.0\ [1.0,9.0]$\\
\bottomrule
\end{tabularx}
\end{table}

\begin{figure}[H]
\centering
\includegraphics[width=\linewidth]{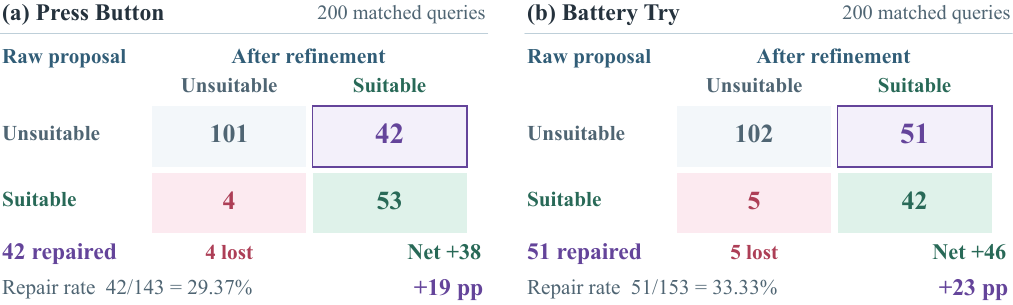}
\caption{\textbf{Changes in local applicability.} Rows group proposals by initial suitability. Columns show suitability after refinement for 200 paired queries per task. Repair rates use only the initially unsuitable proposals. Net gains also account for proposals that lose applicability.}
\label{fig:refinement_matrix}
\end{figure}

On PB, refinement repairs 42 motions and loses four, for a net gain of 38 applicable actions. On BT, 51 repairs and five losses yield 46 additional applicable actions (Figure~\ref{fig:refinement_matrix}).
Refined also exceeds Candidate-null by 6.5 and 5.0 points, respectively (Table~\ref{tab:refinement_validation}). The proposal thus provides useful guidance even as the decoder corrects it for the current scene.

\Needspace{6\baselineskip}
We separately evaluate 50 independent starting states per task to measure the downstream effect of the initial action.
The two branches execute either the Refined or Candidate-null four-command prefix, then use the same frozen Candidate-null continuation controller with matched subsequent randomness rules and each branch's actual history.
Table~\ref{tab:terminal_validation} and Figure~\ref{fig:intervention_contrasts} show seven additional PB successes and eight additional BT successes after the experience-guided prefix, connecting the improved initial action to final task completion.

\begin{table}[H]
\centering\small
\caption{\textbf{Final success after one initial action intervention.} Both branches use the same Candidate-null continuation controller after the four-command prefix. Differences are percentage points with paired 95\% intervals.}
\label{tab:terminal_validation}
\begin{tabular}{lcccc}
\toprule
\theadrow
\thdr{Task} & \thdr{Refined prefix} & \thdr{Null prefix} & \thdr{Difference [95\% CI]} & \thdr{Exact $p$}\\
\midrule
PB & 40/50 & 33/50 & $+14\ [4,26]$ & 0.03906\\
BT & 35/50 & 27/50 & $+16\ [4,28]$ & 0.02148\\
\bottomrule
\end{tabular}
\end{table}

\begin{figure}[H]
\centering
\includegraphics[width=\linewidth]{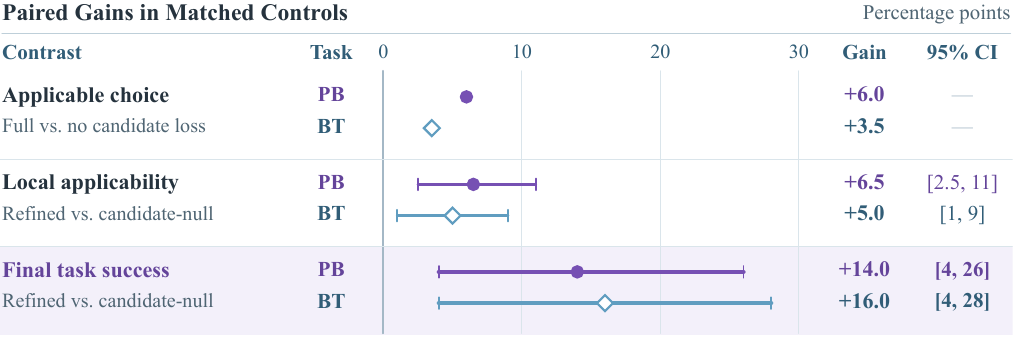}
\caption{\textbf{Paired gains on Press Button (PB) and Battery Try (BT).}
Choice and local applicability use the same 200 queries per task (Tables~\ref{tab:candidate_regularizer_validation} and~\ref{tab:refinement_validation}). Final success uses 50 paired starts per task with a common controller after the first four commands (Table~\ref{tab:terminal_validation}). Markers show the gain over the control in each row. Horizontal bars give the paired 95\% intervals from Tables~\ref{tab:refinement_validation} and~\ref{tab:terminal_validation}.}
\label{fig:intervention_contrasts}
\end{figure}

\Needspace{5\baselineskip}
\subsubsection{Spatial Mismatch in Corresponding Base Scenes}
\label{app:spatial_validation}
We translate the PB button group along the world $x$ axis by 0, 5, or 10\,cm in the same 50 corresponding base scenes, keeping the robot, camera, task rules, and trained models fixed.
Table~\ref{tab:spatial_validation} reports success and the change in the Full--Pooled gap relative to the 0-cm condition; resampling preserves all outcomes from each corresponding scene.

\begin{table}[H]
\centering\small
\setlength{\tabcolsep}{5pt}
\caption{\textbf{PB success under target displacement.} Differences are percentage points. Less degradation is the paired increase in the Full--Pooled gap relative to 0\,cm, with a directly computed 95\% interval.}
\label{tab:spatial_validation}
\begin{tabular}{lcccc}
\toprule
\theadrow
\thdr{Displacement} & \thdr{Full} & \thdr{Pooled} & \thdr{Gap [95\% CI]} & \thdr{Less degradation [95\% CI]}\\
\midrule
0\,cm & 41/50 & 35/50 & $+12\ [2,22]$ & ---\\
5\,cm & 37/50 & 25/50 & $+24\ [12,36]$ & $+12\ [2,24]$\\
10\,cm & 35/50 & 23/50 & $+24\ [12,38]$ & $+12\ [2,22]$\\
\bottomrule
\end{tabular}
\end{table}

\begin{figure}[H]
\centering
\begin{minipage}[c]{0.48148\linewidth}
\centering
\includegraphics[width=\linewidth]{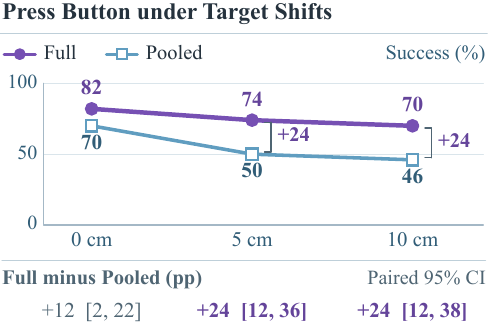}
\end{minipage}\hfill
\begin{minipage}[c]{0.48148\linewidth}
\caption{\textbf{Success after moving the target.} Full and Pooled use the same 50 base scenes at each displacement. Full loses 12 percentage points less success than Pooled at both shifted positions relative to the original location. Brackets show paired 95\% intervals for the success gaps.}
\label{fig:spatial_shift}
\end{minipage}
\end{figure}

Full retains 74\% and 70\% success at the shifted positions, exceeding Pooled by 24 points in both cases (Figure~\ref{fig:spatial_shift}).
Its 12-point reduction in degradation has a positive paired interval at each displacement, showing that the Full advantage persists as spatial mismatch increases. This supports the complete adaptation, assessment, and refinement pipeline for using familiar motion at a changed target location: the retrieved action provides reusable structure, while the current observation guides the correction needed for execution.

\Needspace{5\baselineskip}
\subsubsection{Independent Sources and Stronger Cross-Task Interference}
\label{app:bank_validation}
Figure~\ref{fig:bank_composition}a evaluates natural expansion across four tasks. Here we vary the sources retrieved for BT on the same 50 starts.
We expand the BT bank under native retrieval, then replace 24 of 32 slots with visually similar events from other tasks whose stage or effect is unsuitable. Each replacement preserves the donor's action and effect.

\begin{table}[H]
\centering\small
\setlength{\tabcolsep}{4pt}
\caption{\textbf{BT source expansion and 75\% cross-task interference.} Sources count distinct demonstrations represented in the candidate pools. The gap is Full minus Pooled.}
\label{tab:bank_validation}
\begin{tabularx}{\linewidth}{Xrccc}
\toprule
\theadrow
\thdr{Repertoire condition} & \thdr{Sources} & \thdr{Full} & \thdr{Pooled} & \thdr{Gap (pp)}\\
\midrule
Original BT source subset & 41 & 32/50 & 28/50 & $+8$\\
Additional BT sources, native retrieval & 49 & 29/50 & 21/50 & $+16$\\
Expanded sources + 75\% cross-task replacement & 421 & 28/50 & 15/50 & $+26$\\
\bottomrule
\end{tabularx}
\end{table}

\begin{figure}[H]
\centering
\includegraphics[width=\linewidth]{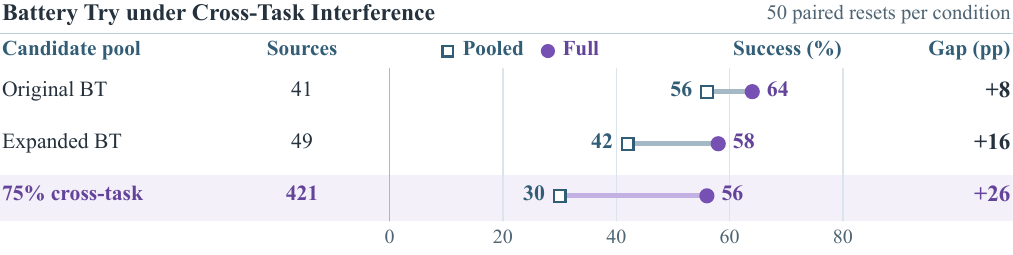}
\caption{\textbf{Success on Battery Try as the candidate pool changes.} Each line connects the success rates of Pooled and Full on the same 50 starts (Table~\ref{tab:bank_validation}).}
\label{fig:cross_task}
\end{figure}

As the number of distinct BT demonstrations in the pools rises from 41 to 49, Full loses three successes and Pooled loses seven. The gap therefore widens from 8 to 16 percentage points (Figure~\ref{fig:cross_task}).
Replacing three quarters of the slots with cross-task events costs Full one further success and Pooled six.
The resulting 26-point gap complements the ablation in Figure~\ref{fig:experience_distraction}. When actions look alike but lead to different outcomes, checking their effects helps preserve the value of retrieval.

\endgroup

\begingroup
\section{Controlled Withdrawal and Rollout Uncertainty}
\label{app:supplementary_fixed}
\subsection{Battery Try: Same-State Candidate Withdrawal}
\label{app:original_q8_withdrawal}
We evaluate candidate influence at a fixed Battery Try state (replan 8) using the task-specialist checkpoint at update 12,000.
The Full action and source are first reproduced from the recorded factual parent. Candidate-null then uses the same checkpoint, observations, factual recollection, and Gaussian draw, setting the shared gate to zero in both the stochastic source and candidate-conditioning pathways.
This recovers the Gaussian source and requirement-only conditioning; replacing the withdrawn candidate leaves the action unchanged. A final Full branch restores the original action and source, with model parameters and buffers unchanged.

For each branch, we independently restore the simulator, controller, task progress, episode history, and random state, then execute the sealed 32-command chunk.
The initial Full reproduces the original parent's endpoint and effect before candidate-null execution.
Table~\ref{tab:original_q8_withdrawal} reports the simulator-measured minimum battery height and the fall predicate $z<0.70$ m.
Full remains above the threshold, candidate-null falls below it, and the repeated Full reproduces its outcome exactly (Figure~\ref{fig:original_q8_withdrawal}).
Matching the factual parent and noise isolates the local stability contribution of recalled experience.

\begin{table}[htbp]
\centering\small
\caption{\textbf{Battery Try: matched withdrawal outcomes.} Each branch executes 32 native commands from one parent. Height, fall, and next-interaction completion retain their distinct criteria.}
\label{tab:original_q8_withdrawal}
\begin{tabularx}{\linewidth}{Xccc}
\toprule
\theadrow
\thdr{Branch} & \thdr{Minimum height (m)} & \thdr{Fell below threshold} & \thdr{Strict completion}\\
\midrule
Full & 0.759883 & No & 0\\
Candidate-null & 0.311422 & Yes & 0\\
Full repeat & 0.759883 & No & 0\\\bottomrule
\end{tabularx}
\end{table}

This dependent, single-state intervention measures stability over the declared command horizon.
All three branches have zero strict next-interaction completion at that horizon; stability, interaction completion, and full-task success therefore retain their respective measurement units.
Complete-task evidence for proposal-informed initialization and consequence comparison is provided by Table~\ref{tab:ablation}, with control definitions in Appendix~\ref{app:ablation_defs}.

\begin{figure}[H]
\centering
\begin{minipage}[c]{0.48148\linewidth}
\centering
\includegraphics[width=\linewidth]{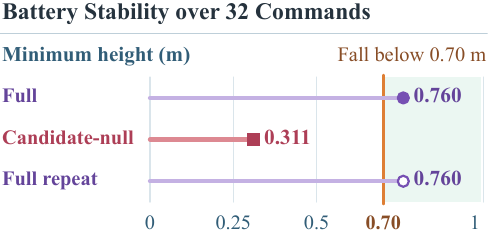}
\end{minipage}\hfill
\begin{minipage}[c]{0.48148\linewidth}
\caption{\textbf{Minimum battery height at a single restored state.} The orange line marks the simulator's fall threshold. Each branch starts with the same checkpoint, observations and noise. The repeated Full branch reproduces the original height. No branch completes the next interaction within the 32-command window.}
\label{fig:original_q8_withdrawal}
\end{minipage}
\end{figure}

\subsection{Rollout Uncertainty by Evaluation Setting}
\label{app:reported_intervals}
Table~\ref{tab:reported_intervals} reports counts for the shared policy in Table~\ref{tab:rmbench} and one fixed specialist checkpoint per task.
For each fixed policy we compute a marginal 95\% Wilson interval from independent binary trials on that task.
The physical controller uses 20 trials per task.

\begin{table}[H]
\centering\small
\caption{\textbf{Success counts and task-level Wilson intervals (\%).} Each RMBench interval summarizes 100 rollouts of a fixed policy on one task. The shared policy searches the mixed bank and the specialists use task-aware retrieval. Table~\ref{tab:ablation} averages specialist results over three training seeds.}
\label{tab:reported_intervals}
\begin{tabular}{lcccc}
\toprule
\theadrow
&\multicolumn{2}{c}{\tgroup{Shared policy}}&\multicolumn{2}{c}{\tgroup{Task specialists}}\\
\cmidrule(lr){2-3}\cmidrule(lr){4-5}
\theadrow
\thdr{RMBench task} & \thdr{Successes} & \thdr{95\% interval} & \thdr{Successes} & \thdr{95\% interval}\\
\midrule
Observe and Pick Up & 33/100 & [24.6, 42.7] & 25/100 & [17.5, 34.3] \\
Rearrange Blocks & 100/100 & [96.3, 100.0] & 87/100 & [79.0, 92.2] \\
Put Back Block & 100/100 & [96.3, 100.0] & 100/100 & [96.3, 100.0] \\
Swap Blocks & 100/100 & [96.3, 100.0] & 98/100 & [93.0, 99.4] \\
Swap T & 97/100 & [91.5, 99.0] & 96/100 & [90.2, 98.4] \\
Battery Try & 65/100 & [55.3, 73.6] & 64/100 & [54.2, 72.7] \\
Blocks Ranking Try & 100/100 & [96.3, 100.0] & 97/100 & [91.5, 99.0] \\
Cover Blocks & 96/100 & [90.2, 98.4] & 96/100 & [90.2, 98.4] \\
Press Button & 88/100 & [80.2, 93.0] & 92/100 & [85.0, 95.9] \\
\midrule
\theadrow
\multicolumn{3}{l}{\thdr{Physical task}} & \thdr{Successes} & \thdr{95\% interval} \\
\midrule
\multicolumn{3}{l}{B2B} & 17/20 & [64.0, 94.8]\\
\multicolumn{3}{l}{D2B} & 16/20 & [58.4, 91.9]\\
\multicolumn{3}{l}{R2P} & 15/20 & [53.1, 88.8]\\
\multicolumn{3}{l}{SOR} & 15/20 & [53.1, 88.8]\\
\bottomrule
\end{tabular}
\end{table}

The Wilson intervals quantify rollout variability for a fixed policy. Appendix~\ref{app:matched_success_validation} estimates paired differences across matched resets, and Table~\ref{tab:rebuttal_constant_gate} measures variation across training seeds.

\endgroup

\begingroup
\section{Scope, Limitations, and Future Work}
\label{app:scope}
\paragraph{Evaluation coverage.}
We study familiar-object tabletop manipulation with episode-dependent goals, varied layouts, and changes in the available repertoire.
The shared policy searches across training tasks with compatible controls. The separate task-aware and matched studies examine target displacement, independent source expansion, and controlled cross-task interference.
Unified policies on unseen tasks and broader embodiments remain directions for extending this coverage.

\paragraph{Local progress and complete tasks.}
The 120 simulator states establish which proposals can advance the current stage over an uninterrupted action chunk. Closed-loop execution replans after four commands, so we measure full task completion separately.
The expanded-bank comparison in Table~\ref{tab:design} uses one training for each independently trained policy (Appendix~\ref{app:shared_ablation}).
The component study in Table~\ref{tab:ablation} averages three training seeds, and the learned and constant utility comparison in Table~\ref{tab:rebuttal_constant_gate} uses three paired seeds.
Repeating the expanded-bank comparison across seeds would quantify how its gains vary with training.

\paragraph{Reliance and cost.}
Equation~\eqref{eq:source} establishes what the decoder receives at zero gate.
The skill-removal experiment compares observed success with this fallback and with a fixed raw reliance score. The effective gate also reflects eligibility and repetition, so a change in task success alone cannot isolate changes in the raw score.
The deployment measurements in Appendices~\ref{app:recorded_cost} and~\ref{app:matched_cost} use the 8,000-update controls. Measuring inference as the demonstration bank grows would further characterize the cost of effect-guided search.
\endgroup

\section{Reproducibility}
\label{app:reproducibility}
Section~\ref{sec:method} specifies \method{}'s architecture, training objectives, and causal execution procedure.
Appendix~\ref{app:contracts} gives the feature map, adaptation rule, gate inputs, training targets, and the zero-gate argument.
Appendix~\ref{app:protocols} specifies the benchmark interfaces, shared training and retrieval controls, query restoration, and progress metrics.
Tables~\ref{tab:expansion_counts}, \ref{tab:coverage_split} and~\ref{tab:shared_skills} give the corresponding counts for bank expansion, proposal coverage, and skill removal.
Appendix~\ref{app:realworld} describes the physical controller and success criteria.

\end{document}